\documentclass[preprint,11pt,3p]{elsarticle}
\usepackage{amsmath,amsthm,amsfonts,amssymb,arydshln}
\usepackage{xcolor}
\usepackage{algorithm}
\usepackage{multirow}
\usepackage{multicol}
\usepackage{booktabs}
\usepackage{algorithmic}
\usepackage{comment}
\usepackage{threeparttable}
\usepackage{tikz}
\usepackage{physics}
\usepackage{graphicx}
\usepackage{float}
\usepackage{enumitem}
\usetikzlibrary{arrows.meta, positioning}

\usepackage{mathrsfs}
\usepackage{sectsty}
\definecolor{astral}{RGB}{46,116,181}
\sectionfont{\color{astral}}
\newtheorem{theorem}{Theorem}[section]
\newtheorem{lemma}[theorem]{Lemma}

\newtheorem{definition}[theorem]{Definition}

\usepackage{hyperref}
\usepackage{subfigure}
\usepackage{scalerel}
\usepackage{stackengine,wasysym}

\usepackage{tikz}
\pgfdeclarelayer{bg} 
\pgfsetlayers{bg,main}

\usepackage{tikz,xcolor}
\definecolor{lime}{HTML}{A6CE39}
\definecolor{lightblue}{rgb}{0.0, 0.0, 0.5}
\DeclareRobustCommand{\orcidicon}{%
	\begin{tikzpicture}
	\draw[lime, fill=lime] (0,0)
	circle [radius=0.16]
	node[white] {{\fontfamily{qag}\selectfont \tiny ID}};
	\draw[white, fill=white] (-0.0625,0.095)
	circle [radius=0.007];
	\end{tikzpicture}
	\hspace{-2mm}
}
\foreach \x in {A, ..., Z}{%
	\expandafter\xdef\csname orcid\x\endcsname{\noexpand\href{https://orcid.org/\csname orcidauthor\x\endcsname}{\noexpand\orcidicon}}
}

\newcommand{\F}{{\mathrm F}}

\begin{document}
\begin{frontmatter}
\title{ 
Transformation Formulas for the Dual Moore--Penrose Generalized Inverse with Applications to Motion Estimation and Load Reconstruction
}
\author[a]{Yue Zhao}
\ead{yuezhao0303@163.com}

\author[b]{Daochang Zhang\corref{cor1}}
\ead{daochangzhang@126.com}
\cortext[cor1]{Corresponding author.}

\address[a]{Department of Math \& Stat, Georgia State University, Atlanta, GA 30303, USA}
\address[b]{College of Mathematics, Changchun Normal University, Changchun 130032, P.R. China.}

\begin{abstract}
We extend transformation formulas for the Moore--Penrose inverse to the dual Moore--Penrose generalized inverse (DMPGI) of dual complex matrices under suitable conditions. Two mechanical applications address reconstruction
and sensitivity analysis under geometric calibration perturbations. For motion estimation from collinear markers, we recover the observable motion components and identify the undetermined rotation about the marker axis. For an elastically supported planar rigid body, we
reconstruct an equivalent load and
show how it changes with the load position while
the fitted response remains unchanged.
\end{abstract}

\end{frontmatter}

\section{Introduction}

In motion estimation and load identification, the
coefficient matrix reflects both the mechanical model and the observation geometry. Generalized inverses have been used to recover motion parameters from kinematic constraints \cite{DFPU2018,Udwadia2021}
and to identify equivalent loads from structural
responses \cite{Esposito2022}. Perturbations in geometric calibration parameters alter the coefficient matrix and can affect the
reconstructed quantities. Dual matrix methods
represent a coefficient matrix together with its
first-order variation and have been applied in
kinematics and sensor calibration
\cite{Rigidbody2, Condurache2016, Kinematic}. 

Pennestr{\`i} et al. \cite{PVD2018} developed
computational methods for dual generalized inverses and applied them to spatial linkage synthesis. De Falco et al. \cite{DFPU2018} examined the Penrose conditions satisfied by dual inverse formulas and their applications to rigid-body kinematics. Udwadia \cite{Udwadia2021} studied the solvability of linear dual equations and their generalized inverse solutions.
The four Penrose equations define the DMPGI, whose existence depends on a compatibility condition between the standard and infinitesimal parts \cite{DOall2020,defMP}. The compact dual singular value decomposition developed in \cite{Brain} provides the factorization used below to derive the transformation formulas.

When the geometric dependence of a coefficient matrix is represented by the factors $X$ and $Y$ in $M=XNY$, transformation formulas relate $M^\dagger$ to $N^\dagger$ and these factors.
Even when $X$ and $Y$ are invertible, the
Moore--Penrose inverse generally differs from
$Y^{-1}N^\dagger X^{-1}$. Castro-Gonz\'alez, Mart\'inez-Serrano, and Robles \cite{GMJ18} established representations of $(XNY)^\dagger$ for complex matrices under suitable conditions on the factors. We extend these formulas for dual complex matrices multiplied by invertible factors on either or both sides, together with representations of the associated projectors. The DMPGI of the central factor is assumed to exist, and the transformation factors satisfy specified projector identities.

Two mechanical applications illustrate the transformation formulas in motion estimation from collinear markers and equivalent load reconstruction for an elastically
supported planar rigid body. In both cases, the dual formulation determines the first-order sensitivity of the reconstructed quantities
to geometric calibration perturbations.
 
The paper is organized as follows.
Section~2 introduces the notation and basic properties of dual complex matrices and the DMPGI, together with the auxiliary lemmas used in the analysis. Section~3 establishes the transformation formulas for dual complex matrices.
Sections~4 and~5 apply these formulas to rigid-body motion estimation and load reconstruction for an elastically supported planar rigid body, respectively.

\section{Preliminaries and key lemmas}
This section introduces the notation and basic properties of dual complex matrices and the DMPGI, together with the auxiliary results used in subsequent sections. 

Throughout, $\mathbb C$ denotes the field of complex numbers, while $I_n$ and $O$ denote the identity matrix of order $n$ and a zero matrix of the appropriate size, respectively. Let $\mathbb D$ denote the algebra of dual numbers over $\mathbb C$, with elements of the form $\widehat a=a+\varepsilon a_0$, where $a,a_0\in\mathbb C$ and $\varepsilon^2=0$. The conjugation is defined by
$\widehat a^*=a^*+\varepsilon a_0^*.$
For a dual vector $\widehat x=x+\varepsilon x_0\in\mathbb D^n$, with $x,x_0\in\mathbb C^n$, the norm is defined as
\[
\|\widehat x\|=
\begin{cases}
\displaystyle
\|x\|_2+\varepsilon
\frac{\operatorname{Re}(x^*x_0)}{\|x\|_2},
& x\neq 0,\\[2mm]
\varepsilon\|x_0\|_2,
& x=0.
\end{cases}
\]

Let $\mathbb{DC}^{m\times n}$ denote the set of all $m\times n$ dual complex matrices. Each $\widehat F\in\mathbb{DC}^{m\times n}$ can be uniquely written as
\[
\widehat F=F+\varepsilon F_0,
\qquad
F,F_0\in\mathbb C^{m\times n}.
\]
in which $F$ is the standard part and $F_0$ is the infinitesimal part. The matrix $\widehat F$ is called appreciable if $F\neq O$ and infinitesimal if $F=O$. We write $\mathcal R(\widehat F)$ for its range and $\mathcal N(\widehat F)$ for its null space. 

A square dual complex matrix $\widehat X$ is called Hermitian if $\widehat X=\widehat X^*=X^*+\varepsilon X_0^*$. Equivalently, both $X$ and $X_0$ are Hermitian \cite{1.1}. If $\widehat X$ is invertible, then $\widehat X$ is Hermitian if and only if $\widehat X^{-1}$ is Hermitian. Following \cite{Brain}, a dual complex matrix $\widehat C=C+\varepsilon C_0$
is called diagonal if both $C$ and $C_0$ are diagonal matrices. For $\widehat C\in\mathbb{DC}^{n\times n}$, unitarity is defined by $\widehat C^*\widehat C=I_n,$ which also implies $\widehat C\widehat C^*=I_n$.

We next recall the definition of DMPGI. Let
$\widehat W=W+\varepsilon W_0
\in\mathbb{DC}^{m\times n}$. A matrix $\widehat Y\in\mathbb{DC}^{n\times m}$ is called the DMPGI of $\widehat W$ if
\begin{equation}\label{defdmpgi}
\begin{aligned}
\widehat W\widehat Y\widehat W=\widehat W,\quad
\widehat Y\widehat W\widehat Y=\widehat Y,\quad
(\widehat W\widehat Y)^*=\widehat W\widehat Y,\quad
(\widehat Y\widehat W)^*=\widehat Y\widehat W.
\end{aligned}
\end{equation}
When such a matrix exists, it is unique and is denoted by
$\widehat W^\dagger$ \cite{defMP}. The matrices
$E_{\widehat W}=
I_n-\widehat W^\dagger\widehat W,$ and $
F_{\widehat W}=
I_m-\widehat W\widehat W^\dagger
$ are the orthogonal projectors onto
$\mathcal N(\widehat W)=
\mathcal R(\widehat W^*)^\perp$ and $
\mathcal N(\widehat W^*)=
\mathcal R(\widehat W)^\perp,
$ respectively. 

The DMPGI need not exist for an arbitrary dual complex matrix \cite{DOall2020}. The following result of Wang \cite{defMP} gives a necessary and sufficient condition for its existence and an explicit
expression when it exists.
\begin{lemma}\label{DMPGIexists}
Let $\widehat W=W+\varepsilon W_0\in\mathbb{DC}^{m\times n}$.
The DMPGI of $\widehat W$ exists if and only if
$(I_m-WW^\dagger)W_0(I_n-W^\dagger W)=O.$
Moreover, whenever it exists,
$\widehat W^\dagger=W^\dagger-\varepsilon R,$
where
$R=
W^\dagger W_0W^\dagger-
(W^*W)^\dagger W_0^*(I_m-WW^\dagger)-
(I_n-W^\dagger W)W_0^*(WW^*)^\dagger.
$
\end{lemma}

For convenience, we introduce the following notation
\[
\mathbb{DC}_z^{m\times n}
=\left\{\widehat{G}\;\middle|\;
\widehat{G}=G+\varepsilon G_0\in \mathbb{DC}^{m\times n},\ 
(I_m-GG^\dagger)G_0(I_n-G^\dagger G)=O
\right\}.
\]
Equivalently, \(\mathbb{DC}_z^{m\times n}\) denotes the class of all dual complex matrices \(\widehat{G}\) for which the DMPGI exists.

We next recall the definition of the compact dual singular value decomposition and two preliminary lemmas from \cite{Brain}.
\begin{definition}
Let $\widehat A\in \mathbb{DC}^{m\times n}$. A factorization of the form
$\widehat A=\widehat U\widehat\Sigma \widehat V^{*}$
is called a compact dual singular value decomposition (CDSVD) of $\widehat A$ if there exist $\widehat U\in \mathbb{DC}^{m\times r}$ and
$\widehat V\in \mathbb{DC}^{n\times r}$ both have orthonormal columns, and
$\widehat\Sigma\in \mathbb{DR}^{r\times r}$
is diagonal positive.
\end{definition}

\begin{lemma}\cite[Theorem 5.2]{Brain}\label{MP-CDSVD-equivalent}
Let \(\widehat A=A+\varepsilon A_0\in\mathbb{DC}^{m\times n}\) with \(m\ge n\). Assume that $A=U\Sigma V^*$
is a compact SVD of \(A\), where \(U\in\mathbb{C}^{m\times r}\) and \(V\in\mathbb{C}^{n\times r}\) both have orthonormal columns, and \(\Sigma\in\mathbb{R}^{r\times r}\) is diagonal positive. Then the following statements are equivalent:
\begin{enumerate}
\item $(I_m-UU^*)A_0(I_n-VV^*)=O_{m\times n}$;
\item \(\widehat A\) admits a CDSVD;
\item The DMPGI \(\widehat A^\dagger\) of \(\widehat A\) exists, and
\begin{equation*}
\widehat A^\dagger=
V\Sigma^{-1}U^*
+\varepsilon\Big[
(I_n-VV^*)A_0^*U\Sigma^{-2}U^*
+V\Sigma^{-2}V^*A_0^*(I_m-UU^*)
- V\Sigma^{-1}U^*A_0V\Sigma^{-1}U^*
\Big].
\end{equation*}
\end{enumerate}
\end{lemma}

\begin{lemma}\cite{Brain}\label{basic-properties-dual-matrices}
Suppose that $\widehat A=(\widehat{a_{ij}})\in\mathbb{DC}^{m\times n}$, $\widehat B=B+\varepsilon B_0\in\mathbb{DC}^{n\times p}$,
and $\widehat C=C+\varepsilon C_0\in\mathbb{DC}^{n\times n}$. Then the following hold:
\begin{enumerate}
    \item The transpose of $\widehat A$ is $\widehat A^T=(\widehat{a_{ji}})$. The conjugate transpose of $A$ is
    $\widehat A^*=(\overline{a_{ji}})$. Moreover, $(\widehat A\widehat B)^T=\widehat B^T\widehat A^T$ and $ (\widehat A\widehat B)^*=\widehat B^*\widehat A^*.$

    \item Let $n\ge p$. The dual matrix $\widehat B$ is said to have orthonormal columns if $\widehat B^*\widehat B=I_p.$
    More specifically, this is equivalent to
    $B^*B=I_p,$ and $B^*B_0+B_0^*B=O_p,$
    where $O_p$ denotes the $p\times p$ zero 
    matrix.

    \item The dual matrix $\widehat C$ is called invertible (nonsingular) if $\widehat C\widehat D=\widehat D\widehat C=I_n$ for some $\widehat D\in\mathbb{DC}^{n\times n}$. Such $\widehat D$ is unique and denoted by $\widehat C^{-1}$. In addition, $\widehat C^{-1}=C^{-1}-C^{-1}C_0C^{-1}\varepsilon$.
\end{enumerate}
\end{lemma}

The following properties follow directly from the four equations defining the DMPGI in \eqref{defdmpgi}.

\begin{lemma}\cite{1.1}\label{lem:DMPGI-properties}
Let $\widehat A\in\mathbb{DC}^{m\times n}$. If $\widehat A^\dagger$ exists, then the following statements hold:
\begin{enumerate}
    \item If \(m=n\), then \(\widehat A\) is Hermitian if and only if \(\widehat A^\dagger\) is Hermitian.

    \item 
    $(\widehat A\widehat A^*)^\dagger
    =(\widehat A^\dagger)^*\widehat A^\dagger$, $(\widehat A^*\widehat A)^\dagger
    =\widehat A^\dagger(\widehat A^\dagger)^*,$
    $ (\widehat A^\dagger)^*
    =(\widehat A^*)^\dagger,$
    $\widehat A^\dagger=\widehat A^*(\widehat A\widehat A^*)^\dagger
=(\widehat A^*\widehat A)^\dagger \widehat A^*.$
\end{enumerate}
\end{lemma}

\begin{lemma}\cite{1.1}\label{extend unitary}
If $\widehat U\in \mathbb{DC}^{m\times n}\ (m>n)$ has orthonormal columns, then there exists
$\widehat U_{\perp}\in \mathbb{DC}^{m\times (m-n)}$ such that
$\big[\widehat U\ \ \widehat U_{\perp}\big]\in \mathbb{DC}^{m\times m}$ is dual unitary.
\end{lemma}

\begin{lemma}\cite{1.1}\label{reverse order}
Let $\widehat U\in \mathbb{DC}^{m\times r}$ and $\widehat V\in \mathbb{DC}^{r\times n}$.
Assume that $U$ has full column rank and $V$ has full row rank. Then $(\widehat U\widehat V)^\dagger=
\widehat V^\dagger \widehat U^\dagger.$
\end{lemma}

\begin{lemma}\cite{1.1}\label{lem:full-rank-DMPGI}
Let $\widehat A=A+\varepsilon A_0\in\mathbb{DC}^{m\times n}$.
Then the following statements hold.
\begin{itemize}
    \item[$(i)$] If the standard part $A$ is of full column rank, then
    $\widehat A^{*}\widehat A$ is invertible, and
    \[
    \begin{aligned}
    \widehat A^\dagger
    =(\widehat A^{*}\widehat A)^{-1}\widehat A^{*} =(A^{*}A)^{-1}A^{*}
    +\varepsilon\Big[
    (A^{*}A)^{-1}A_0^{*}
    -(A^{*}A)^{-1}
    (A^{*}A_0+A_0^{*}A)
    (A^{*}A)^{-1}A^{*}
    \Big].
    \end{aligned}
    \]

    \item[$(ii)$] If the standard part $A$ is of full row rank, then
    $\widehat A\widehat A^{*}$ is invertible, and
    \[
    \begin{aligned}
    \widehat A^\dagger
    =\widehat A^{*}
    (\widehat A\widehat A^{*})^{-1} =A^{*}(AA^{*})^{-1}
    +\varepsilon\Big[
    A_0^{*}(AA^{*})^{-1}
    -A^{*}(AA^{*})^{-1}
    (AA_0^{*}+A_0A^{*})
    (AA^{*})^{-1}
    \Big].
    \end{aligned}
    \]
\end{itemize}
\end{lemma}

\section{Transformation formulas for the
DMPGI}
This section derives DMPGI formulas for dual complex matrices multiplied by invertible factors on the left, on the right, or on both sides. We first establish a representation of the
DMPGI of a partitioned dual complex matrix of the form
\begin{align}\label{hatG}
\widehat G=
\begin{bmatrix}
\widehat A & \widehat B\\
\widehat C & \widehat D
\end{bmatrix},
\end{align}
where the blocks have compatible sizes.
\begin{lemma}\label{formula7}
Let $\widehat{G}\in\mathbb{DC}_z^{m\times n}$ be given by \eqref{hatG}, where \(\widehat A\), \(\widehat B\), \(\widehat C\), and \(\widehat D\) are \(k\times l\), \(k\times t\), \(s\times l\), and \(s\times t\) dual complex matrices, respectively. Suppose that $\widehat A^\dagger$ exists, $S_{\widehat A}=\widehat D-\widehat C\widehat A^\dagger \widehat B=O$,  $\mathcal{R}(\widehat B) \subseteq \mathcal{R}(\widehat A)$, and $\mathcal{R}(\widehat C^*) \subseteq \mathcal{R}(\widehat A^*)$. Then
\[
\widehat{G}^{\dagger}
=
\begin{bmatrix}
I\\
(\widehat{A}^{\dagger}\widehat{C})^{*}
\end{bmatrix}
\left(
I+\widehat{A}^{\dagger}\widehat{C}(\widehat{A}^{\dagger}\widehat{C})^{*}
\right)^{-1}
\widehat{A}^{\dagger}
\left(
I+(\widehat{B}\widehat{A}^{\dagger})^{*}\widehat{B}\widehat{A}^{\dagger}
\right)^{-1}
\begin{bmatrix}
I & (\widehat{B}\widehat{A}^{\dagger})^{*}
\end{bmatrix}.
\]

If \(\widehat{G}^{\dagger}\) is written in \(2\times 2\) block form, then
\[
\widehat{G}^{\dagger}
=
\begin{bmatrix}
\widehat{T} & \widehat{T}(\widehat{B}\widehat{A}^{\dagger})^{*}\\
(\widehat{A}^{\dagger}\widehat{C})^{*}\widehat{T}
&
(\widehat{A}^{\dagger}\widehat{C})^{*}\widehat{T}(\widehat{B}\widehat{A}^{\dagger})^{*}
\end{bmatrix},
\]
where
$\widehat{T}=
\left(
I+(\widehat{A}^{\dagger}\widehat{C})(\widehat{A}^{\dagger}\widehat{C})^{*}
\right)^{-1}
\widehat{A}^{\dagger}
\left(
I+(\widehat{B}\widehat{A}^{\dagger})^{*}\widehat{B}\widehat{A}^{\dagger}
\right)^{-1}.
$
\end{lemma}

\begin{proof}
    Under the assumptions $\mathcal{R}(\widehat B) \subseteq \mathcal{R}(\widehat A)$ and $\mathcal{R}(\widehat C^*) \subseteq \mathcal{R}(\widehat A^*)$, equivalently, $E_{\widehat A}\widehat B=0$ and $\widehat CF_{\widehat A}=0$, and assuming further that $S_{\widehat {A}}=O$, we have $\widehat A\widehat A^\dagger \widehat B=\widehat B,$ $\widehat C\widehat A^\dagger \widehat A=\widehat C.$ Then $\widehat G$ admits the following decomposition
\[
\widehat G
=
\begin{bmatrix}
I_k\\
\widehat C\widehat A^\dagger
\end{bmatrix}
\widehat A
\begin{bmatrix}
I_l & \widehat A^\dagger \widehat B
\end{bmatrix}.
\]
Let
$\widehat U:=
\begin{bmatrix}
I_k\\
\widehat C\widehat A^\dagger
\end{bmatrix},$ and $
\widehat V:=
\begin{bmatrix}
I_l & \widehat A^\dagger \widehat B
\end{bmatrix}.$
Then
$\widehat G=\widehat U\widehat A \widehat V.$
Since \(U\) is of full column rank and \(V\) is of full row rank, by Lemma \ref{lem:full-rank-DMPGI}, we obtain
\[
\widehat U^\dagger
=
\left(I_k+(\widehat C\widehat A^\dagger)^*(\widehat C\widehat A^\dagger)\right)^{-1}
\begin{bmatrix}
I_k & (\widehat C\widehat A^\dagger)^*
\end{bmatrix},
\]
and
\[
\widehat V^\dagger
=
\begin{bmatrix}
I_l\\
(\widehat A^\dagger \widehat B)^*
\end{bmatrix}
\left(I_l+(\widehat A^\dagger \widehat B)(\widehat A^\dagger \widehat B)^*\right)^{-1}.
\]
We claim that
\begin{align}\label{Gplus}
\widehat G^\dagger=V^\dagger \widehat A^\dagger U^\dagger .
\end{align}
To prove this, set
$
X:=\widehat V^\dagger \widehat A^\dagger \widehat U^\dagger .
$
We verify that \(X\) satisfies the four Penrose equations \eqref{defdmpgi} for \(\widehat G\).

Indeed, we compute
\begin{align*}
\widehat G X \widehat G
=(\widehat U\widehat A \widehat V)(\widehat V^\dagger \widehat A^\dagger U^\dagger)(\widehat U\widehat A \widehat V)
=\widehat U\widehat A (\widehat V\widehat V^\dagger)\widehat A^\dagger (\widehat U^\dagger \widehat U)\widehat A \widehat V.
\end{align*}
Since \(\widehat V\) is of full row rank and \(\widehat U\) is of full column rank, we have $\widehat V\widehat V^\dagger=I_l,$ and $ \widehat U^\dagger \widehat U=I_k.$ 
Therefore,
$
\widehat G X \widehat G
=\widehat U\widehat A \widehat A^\dagger \widehat A \widehat V
=\widehat U\widehat A \widehat V=\widehat G.
$ Moreover,
\begin{align*}
X\widehat G X
=(\widehat V^\dagger \widehat A^\dagger \widehat U^\dagger)(\widehat U\widehat A \widehat V)(\widehat V^\dagger \widehat A^\dagger \widehat U^\dagger)=\widehat V^\dagger \widehat A^\dagger (\widehat U^\dagger \widehat U)\widehat A (\widehat V\widehat V^\dagger)\widehat A^\dagger \widehat U^\dagger=\widehat V^\dagger \widehat A^\dagger \widehat A \widehat A^\dagger \widehat U^\dagger=\widehat V^\dagger \widehat A^\dagger \widehat U^\dagger=X.
\end{align*}
Before proceeding to the verification of the last two Penrose equations, we make the following observation. Let
$
\widehat P:=\widehat A\widehat A^\dagger$, $\widehat Q:=\widehat A^\dagger \widehat A$. Then \(\widehat P\) and \(\widehat Q\) are Hermitian idempotents. Define \(\widehat Z:=\widehat C\widehat A^\dagger\) and \(\widehat Y:=\widehat A^\dagger \widehat B\). Moreover, since
$\widehat C\widehat A^\dagger \widehat A=\widehat C$, $\widehat A\widehat A^\dagger \widehat B=\widehat B$, we have
\[
\widehat Z\widehat P=\widehat Z,\qquad \widehat P\widehat Z^*=\widehat Z^*,\qquad \widehat Q\widehat Y=\widehat Y,\qquad \widehat Y^*\widehat Q=\widehat Y^*.
\]
It follows that
\[
\widehat U^*\widehat U=I_k+\widehat Z^*\widehat Z,\qquad \widehat V\widehat V^*=I_l+\widehat Y\widehat Y^*,
\]
and therefore
\[
\widehat P(\widehat U^*\widehat U)=(\widehat U^*\widehat U)\widehat P,\qquad \widehat Q(\widehat V\widehat V^*)=(\widehat V\widehat V^*)\widehat Q.
\]

We next verify the third Penrose equation.
\begin{align*}
\widehat G X
=(\widehat U\widehat A \widehat V)(\widehat V^\dagger \widehat A^\dagger \widehat U^\dagger)=\widehat U\widehat A(\widehat V\widehat V^\dagger)\widehat A^\dagger \widehat U^\dagger=\widehat U\widehat A\widehat A^\dagger \widehat U^\dagger=\widehat U\widehat P\widehat U^\dagger.
\end{align*}
Since
$\widehat U^\dagger=(\widehat U^*\widehat U)^{-1}\widehat U^*$ and $
(\widehat U^\dagger)^*=\widehat U(\widehat U^*\widehat U)^{-1}$,
we have
\begin{align*}
(\widehat G X)^*
=(\widehat U\widehat P\widehat U^\dagger)^*=(\widehat U^\dagger)^*\widehat P^*\widehat U^*=\widehat U(\widehat U^*\widehat U)^{-1}\widehat P\widehat U^*.
\end{align*}
Because \(\widehat P=\widehat P^*\) and \(\widehat P\) commutes with \((\widehat U^*\widehat U)^{-1}\), it follows that
\[
\widehat U(\widehat U^*\widehat U)^{-1}\widehat P\widehat U^*
=
\widehat U\widehat P(\widehat U^*\widehat U)^{-1}\widehat U^*
=
\widehat U\widehat P\widehat U^\dagger
=
\widehat G X.
\]
Thus $(\widehat G X)^*=\widehat G X.$
It remains to verify the fourth Penrose equation. Similarly,
\begin{align*}
X\widehat G
=(\widehat V^\dagger \widehat A^\dagger \widehat U^\dagger)(\widehat U\widehat A \widehat V)=\widehat V^\dagger \widehat A^\dagger (\widehat U^\dagger \widehat U)\widehat A \widehat V=\widehat V^\dagger \widehat A^\dagger \widehat A \widehat V=\widehat V^\dagger \widehat Q\widehat V.
\end{align*}
Since
$
\widehat V^\dagger=\widehat V^*(\widehat V\widehat V^*)^{-1}
$ and $
(\widehat V^\dagger)^*=(\widehat V\widehat V^*)^{-1}\widehat V
$, we obtain
\begin{align*}
(X\widehat G)^*
=(\widehat V^\dagger \widehat Q\widehat V)^*=\widehat V^*\widehat Q^*(\widehat V^\dagger)^*=\widehat V^*\widehat Q(\widehat V\widehat V^*)^{-1}\widehat V.
\end{align*}
Because \(\widehat Q=\widehat Q^*\) and \(\widehat Q\) commutes with \((\widehat V\widehat V^*)^{-1}\), we get
\[
\widehat V^*\widehat Q(\widehat V\widehat V^*)^{-1}\widehat V
=
\widehat V^*(\widehat V\widehat V^*)^{-1}\widehat Q\widehat V
=
\widehat V^\dagger \widehat Q\widehat V
=
X\widehat G.
\]
Hence, $(X\widehat G)^*=X\widehat G.$ Thus, all four equations in \eqref{defdmpgi} are verified. Substituting the explicit formulas for \(\widehat U^\dagger\) and \(\widehat V^\dagger\) into \eqref{Gplus} yields the desired result, and the proof is complete.
\end{proof}

Based on the CDSVD \cite{Brain} and Lemma \ref{formula7}, we obtain the following theorem.
\begin{theorem}\label{thmab}
Let $\widehat N\in \mathbb{DC}_z^{m\times n}$, $\widehat X\in \mathbb{DC}^{m\times m}$, and $\widehat Y\in \mathbb{DC}^{n\times n}$. The following statements hold.

\begin{enumerate}
\item[$(a)$] Let $\widehat M_1=\widehat X\widehat N$ and $
\widehat R=F_{\widehat N}(I-\widehat X^{-1}).
$ Suppose that $\widehat X$ is nonsingular and
$\widehat X F_{\widehat N}=F_{\widehat N}.$ Then
\begin{align}\label{finalm1}
\widehat M_1^{\dagger}=\widehat N^\dagger \widehat{X}^{-1}[(I+\widehat R)\widehat N\widehat N^\dagger
\bigl(I+\widehat R^{\,*}\widehat R\bigr)^{-1}
(I+\widehat R^{\,*})].
\end{align}
Moreover, $\widehat M_1\widehat M_1^\dagger
=
(I+\widehat R)\widehat N\widehat N^\dagger
\bigl(I+\widehat R^{\,*}\widehat R\bigr)^{-1}
(I+\widehat R^{\,*}).$

\item[$(b)$] Let $\widehat M_2=\widehat N\widehat Y$ and $
\widehat L=(I-\widehat Y^{-1})E_{\widehat N}.
$ Suppose that $\widehat Y$ is nonsingular and
$E_{\widehat N}\widehat Y=E_{\widehat N}.$ Then
\[
\widehat{M}_2^\dagger
=
\left[
(I+\widehat{L}^{*})
(I+\widehat{L}\widehat{L}^{*})^{-1}
\widehat{N}^{\dagger}\widehat{N}
(I+\widehat{L})
\right]
\widehat{Y}^{-1}\widehat{N}^{\dagger}.
\] 
Moreover, $\widehat M_2^\dagger \widehat M_2
=
(I+\widehat L^{\,*})
\bigl(I+\widehat L\widehat L^{\,*}\bigr)^{-1}
\widehat N^\dagger \widehat N
(I+\widehat L).$
\end{enumerate}
\end{theorem}

\begin{proof}
(a) By Lemma \ref{MP-CDSVD-equivalent}, we get $\widehat N=N+\varepsilon N_0$ admits a compact dual singular value decomposition and
$r:=\operatorname{rank}(N)$, there exist
$\widehat U_1\in\mathbb{DC}^{m\times r}$ and
$\widehat V_1\in\mathbb{DC}^{n\times r}$ with orthonormal columns such that
\[
\widehat N=\widehat U_1\widehat\Sigma \widehat V_1^{\,*},
\]
where \(\widehat\Sigma=\operatorname{diag}(\widehat\sigma_1,\ldots,\widehat\sigma_r)\in\mathbb{DR}^{r\times r}\) is diagonal with positive appreciable entries, i.e., the standard part of each \(\widehat\sigma_i\) is strictly positive. By Lemma \ref{extend unitary}, we further extend $\widehat U_1$ and $\widehat V_1$ to dual unitary matrices
\[
\widehat U=[\widehat U_1\ \widehat U_2]\in \mathbb{DC}^{m\times m},\qquad
\widehat V=[\widehat V_1\ \widehat V_2]\in \mathbb{DC}^{n\times n},
\]
we can rewrite $\widehat N$ as
\[
\widehat N
=
\widehat U
\begin{bmatrix}
\widehat\Sigma & O\\
O & O
\end{bmatrix}
\widehat V^{\,*}.
\]
Accordingly, the DMPGI of $\widehat N$ and the orthogonal projector
$F_{\widehat N}$ are given by
\[
\widehat N^\dagger
=
\widehat V
\begin{bmatrix}
\widehat\Sigma^{-1} & O\\
O & O
\end{bmatrix}
\widehat U^{\,*},
\qquad
F_{\widehat N}
=
\widehat U
\begin{bmatrix}
O & O\\
O & I_{m-r}
\end{bmatrix}
\widehat U^{\,*}.
\]
For \(\widehat X \in \mathbb{DC}^{m\times m}\) satisfying \(\widehat X F_{\widehat N}=F_{\widehat N}\), partition \(\widehat U^{*}\widehat X\widehat U\) as
\[
\widehat U^{\,*}\widehat X\widehat U=
\begin{bmatrix}
\widehat X_1 & \widehat X_3\\
\widehat X_2 & \widehat X_4
\end{bmatrix},
\]
with $\widehat X_1$ an $r\times r$ submatrix.
Under the condition $\widehat X F_{\widehat N}=F_{\widehat N}$, we get
\[
\widehat X
=
\widehat U
\begin{bmatrix}
\widehat X_1 & O\\
\widehat X_2 & I_{m-r}
\end{bmatrix}
\widehat U^{\,*}.
\] 
Since $\widehat X$ is nonsingular, it follows that $\widehat X_1$ is nonsingular, we have
\[
\widehat X^{-1}=\widehat U
\begin{bmatrix}
\widehat X_1^{-1} & O\\
-\widehat X_2\widehat X_1^{-1} & I_{m-r}
\end{bmatrix}
\widehat U^*:=\widehat U
\begin{bmatrix}
\widehat X_1^{-1} & O\\
-\widehat G & I_{m-r}
\end{bmatrix}
\widehat U^*.
\]
Then
\begin{align}\label{Rhat}
    \widehat R=F_{\widehat N}(I-\widehat X^{-1})=\widehat U
\begin{bmatrix}
O & O\\
\widehat X_2\widehat X_1^{-1} & O
\end{bmatrix}
\widehat U^{\,*}=\widehat U
\begin{bmatrix}
O & O\\
\widehat G & O
\end{bmatrix}
\widehat U^*.
\end{align}
Notice that 
\begin{align}\label{M=XN}
\widehat{M}_1=\widehat{X}\widehat{N}
=\widehat{U}
\begin{bmatrix}
\widehat{X}_1\widehat{\Sigma} & O\\
\widehat{X}_2\widehat{\Sigma} & O
\end{bmatrix}
\widehat{V}^{*}
=
\widehat{U}
\begin{bmatrix}
I_r\\
\widehat{G}
\end{bmatrix}
\widehat{X}_1\widehat{\Sigma}
\begin{bmatrix}
I_r & O
\end{bmatrix}
\widehat{V}^{*}.
\end{align}
Define
\[
\widetilde M_1=\begin{bmatrix}
I_r\\
\widehat{G}
\end{bmatrix}
\widehat{X}_1\widehat{\Sigma}
\begin{bmatrix}
I_r & O
\end{bmatrix},
\qquad\text{so that}\qquad
\widehat M_1=\widehat U\,\widetilde M_1\,\widehat V^{*}.
\]
Note that the standard parts of \(\begin{bmatrix}I_r\\ \widehat G\end{bmatrix}\) and \(\widehat X_1\widehat\Sigma\begin{bmatrix}I_r&O\end{bmatrix}\) have full column rank and full row rank, respectively, then the DMPGI of \(\widetilde M_1\) exists. Since \(\widehat U\) and \(\widehat V\) are dual unitary, we utilize the defining equations of the DMPGI \eqref{defdmpgi} to obtain
\begin{align}\label{mm+}
\widehat M_1^\dagger=\widehat V\,\widetilde M_1^\dagger\,\widehat U^{*}.
\end{align} 
By Lemma \ref{reverse order} yields
\[
\widetilde M_1^\dagger
=
\begin{bmatrix}
I_r\\
O
\end{bmatrix}
(\widehat X_1\widehat\Sigma)^{-1}
\begin{bmatrix}
I_r \\ \widehat{G}\end{bmatrix}^{\dagger}.
\]
Using Lemma \ref{lem:full-rank-DMPGI}, we have
\[
\begin{bmatrix}
I_r\\
\widehat G
\end{bmatrix}^{\dagger}
=
(I_r+\widehat G^{*}\widehat G)^{-1}
\begin{bmatrix}
I_r & \widehat G^{*}
\end{bmatrix}.
\]
Hence,
\[
\widetilde M_1^\dagger
=
\begin{bmatrix}
I_r\\
O
\end{bmatrix}
(\widehat X_1\widehat\Sigma)^{-1}
(I_r+\widehat G^{*}\widehat G)^{-1}
\begin{bmatrix}
I_r & \widehat G^{*}
\end{bmatrix}.
\]
Combining \eqref{mm+} and the above equation, we obtain
\begin{align*}
\widehat M_1^\dagger
&=
\widehat V
\begin{bmatrix}
I_r\\ O
\end{bmatrix}
(\widehat X_1\widehat\Sigma)^{-1}
(I_r+\widehat G^*\widehat G)^{-1}
\begin{bmatrix}
I_r&\widehat G^*
\end{bmatrix}
\widehat U^*
\\
&=
\widehat V
\begin{bmatrix}
\widehat\Sigma^{-1}\widehat X_1^{-1}&O\\
O&O
\end{bmatrix}
\begin{bmatrix}
I_r\\ \widehat G
\end{bmatrix}
(I_r+\widehat G^*\widehat G)^{-1}
\begin{bmatrix}
I_r&\widehat G^*
\end{bmatrix}
\widehat U^*
\\
&=
\widehat N^\dagger\widehat X^{-1}
\widehat U
\begin{bmatrix}
I_r&O\\
\widehat G&O
\end{bmatrix}
\begin{bmatrix}
(I_r+\widehat G^*\widehat G)^{-1}&O\\
O&I_{m-r}
\end{bmatrix}
\begin{bmatrix}
I_r&\widehat G^*\\
O&I_{m-r}
\end{bmatrix}
\widehat U^*
\\
&=
\widehat N^\dagger\widehat X^{-1}
(I+\widehat R)\widehat N\widehat N^\dagger
(I+\widehat R^*\widehat R)^{-1}
(I+\widehat R^*).
\end{align*}
From \eqref{M=XN}, it directly follows that 
\[
\widehat{M}_1\widehat{M}_1^\dagger
=
(I+\widehat{R})\widehat{N}\widehat{N}^\dagger
(I+\widehat{R}^{*}\widehat{R})^{-1}
(I+\widehat{R}^{*}).
\]
\\
(b) Since
$
F_{\widehat N^*}=E_{\widehat N}=E_{\widehat N}^*
$
and
$
E_{\widehat N}\widehat Y=E_{\widehat N},
$
we obtain
$
\widehat Y^*F_{\widehat N^*}=F_{\widehat N^*}.
$
Moreover, since $\widehat Y$ is nonsingular, so is $\widehat Y^*$.
Hence, part~{\rm (a)} is applicable to
$
\widehat M_2^*=\widehat Y^*\widehat N^*.
$
Noting that
\[
F_{\widehat N^*}
\bigl(I-(\widehat Y^*)^{-1}\bigr)
=
E_{\widehat N}
\bigl(I-(\widehat Y^*)^{-1}\bigr)
=
\widehat L^*,
\]
where
$\widehat L=(I-\widehat Y^{-1})E_{\widehat N},$
part~{\rm (a)} yields
\[
(\widehat M_2^*)^\dagger
=
(\widehat N^*)^\dagger(\widehat Y^*)^{-1}
\left[
(I+\widehat L^*)
\widehat N^*(\widehat N^*)^\dagger
(I+\widehat L\widehat L^*)^{-1}
(I+\widehat L)
\right].
\]
Taking the conjugate transpose and using
$
((\widehat N^*)^\dagger)^*=\widehat N^\dagger,
$
we obtain
\[
\widehat M_2^\dagger
=
\left[
(I+\widehat L^*)
(I+\widehat L\widehat L^*)^{-1}
\widehat N^\dagger\widehat N
(I+\widehat L)
\right]
\widehat Y^{-1}\widehat N^\dagger.
\]
Moreover, applying the second assertion of part~{\rm (a)} to
$\widehat M_2^*=\widehat Y^*\widehat N^*$ gives
\begin{align}\label{M2M2}
\widehat M_2^*(\widehat M_2^*)^\dagger
=
(I+\widehat L^*)
(\widehat N^\dagger\widehat N)^*
(I+\widehat L\widehat L^*)^{-1}
(I+\widehat L).
\end{align}
Taking the conjugate transpose of both sides of \eqref{M2M2}, we obtain
\[
\widehat M_2^\dagger\widehat M_2
=
(I+\widehat L^*)
(I+\widehat L\widehat L^*)^{-1}
\widehat N^\dagger\widehat N
(I+\widehat L).
\]
This completes the proof.
\end{proof}

The following theorem extends the preceding formulas to transformations on both sides.
\begin{theorem}\label{XNYXFFEYE}
Let \(\widehat N\in \mathbb{DC}_z^{m\times n}\), \(\widehat X\in \mathbb{DC}^{m\times m}\), \(\widehat Y\in \mathbb{DC}^{n\times n}\), and $\widehat M=\widehat X\widehat N\widehat Y.$ If \(\widehat X\) and \(\widehat Y\) are nonsingular and satisfy
$\widehat X F_{\widehat N}=F_{\widehat N}$ and $E_{\widehat N}\widehat Y=E_{\widehat N},
$ then
\begin{equation*}\label{XNYeq2.1}
\widehat M^\dagger
=
(I+\widehat L^*)(I+\widehat L\widehat L^*)^{-1}
\widehat Y^{-1}\widehat N^\dagger \widehat X^{-1}
(I+\widehat R^*\widehat R)^{-1}(I+\widehat R^*),
\end{equation*}
where
$\widehat R=F_{\widehat N}(I-\widehat X^{-1}),$ and $
\widehat L=(I-\widehat Y^{-1})E_{\widehat N}
$.
\end{theorem}

\begin{proof}
Let $\widehat Z=\widehat Y^{-1}\widehat N^\dagger\widehat X^{-1}.$ Then
\[
\widehat M\widehat Z\widehat M
=
(\widehat X\widehat N\widehat Y)
(\widehat Y^{-1}\widehat N^\dagger\widehat X^{-1})
(\widehat X\widehat N\widehat Y)
=
\widehat X\widehat N\widehat N^\dagger\widehat N\widehat Y
=
\widehat M.
\]
By~\eqref{defdmpgi}, we have
\begin{equation}\label{eq:thm38}
\widehat M^\dagger
=
\widehat M^\dagger\widehat M\widehat M^\dagger
=
\widehat M^\dagger\widehat M
\widehat Z
\widehat M\widehat M^\dagger.
\tag{18}
\end{equation}
Let $\widehat M_1=\widehat X\widehat N$ and $
\widehat M_2=\widehat N\widehat Y.$ Then
$\widehat M=\widehat M_1\widehat Y$ and $
\widehat M=\widehat X\widehat M_2.$
Since $\widehat X$ and $\widehat Y$ are nonsingular, we have
$\mathcal R(\widehat M)=\mathcal R(\widehat M_1)$ and $
\mathcal R(\widehat M^*)=\mathcal R(\widehat M_2^*).$ Therefore,
\[
\widehat M\widehat M^\dagger
=
\widehat M_1\widehat M_1^\dagger,
\qquad
\widehat M^\dagger\widehat M
=
\widehat M_2^\dagger\widehat M_2.
\]
By Theorem~\ref{thmab}, we obtain
\[
\widehat M_1\widehat M_1^\dagger
=
(I+\widehat R)
\widehat N\widehat N^\dagger
(I+\widehat R^*\widehat R)^{-1}
(I+\widehat R^*)
\]
and
\[
\widehat M_2^\dagger\widehat M_2
=
(I+\widehat L^*)
(I+\widehat L\widehat L^*)^{-1}
\widehat N^\dagger\widehat N
(I+\widehat L).
\]
Since $E_{\widehat N}\widehat Y^{-1}=E_{\widehat N}$ and $\widehat X^{-1}F_{\widehat N}=F_{\widehat N},$ the definitions of $\widehat L$ and $\widehat R$ yield
\[
\widehat N^\dagger\widehat N(I+\widehat L)
=
I-\widehat Y^{-1}E_{\widehat N},
\qquad
(I+\widehat R)\widehat N\widehat N^\dagger
=
I-F_{\widehat N}+\widehat R.
\]
Consequently, using
$E_{\widehat N}\widehat N^\dagger=O$ and
$\widehat N^\dagger F_{\widehat N}=O$, we obtain
\[
\widehat N^\dagger\widehat N(I+\widehat L)
\widehat Y^{-1}\widehat N^\dagger
=
(I-\widehat Y^{-1}E_{\widehat N})
\widehat Y^{-1}\widehat N^\dagger=
\widehat Y^{-1}\widehat N^\dagger.
\]
and
\[
\widehat N^\dagger\widehat X^{-1}(I+\widehat R)
\widehat N\widehat N^\dagger
=\widehat N^\dagger\widehat X^{-1}(I-F_{\widehat N}+\widehat R)=\widehat N^\dagger\widehat X^{-1}.
\]
Substituting these identities into~\eqref{eq:thm38} gives
$$
\widehat M^\dagger
=
(I+\widehat L^*)
(I+\widehat L\widehat L^*)^{-1}
\widehat Y^{-1}\widehat N^\dagger\widehat X^{-1}
(I+\widehat R^*\widehat R)^{-1}
(I+\widehat R^*).
$$
\end{proof}

\section{Motion Estimation from Collinear Markers}
\label{subsec:motion-estimation}
The spatial distribution of fiducial points affects the accuracy of rigid-body registration; near-collinear configurations, in
particular, can lead to large registration errors~\cite{West2001}. Motivated by this dependence on measurement geometry, we consider
motion estimation from three exactly collinear markers to examine the loss of observable motion information in the degenerate limit.
We introduce a structured perturbation of the calibrated marker positions that preserves collinearity and keeps the reference point
fixed. This model allows us to distinguish the effect of calibration on the recovered motion from the unobservability imposed by the
marker geometry. We first formulate the calibration and motion models, then apply
Theorem~\ref{thmab}~(a) to derive the calibrated motion estimate
and analyze its first-order sensitivity.

\subsection{Calibration geometry and motion model}
\label{subsec:calibration-model}

Consider three observation points $P_1,P_2,P_3$ attached to a rigid
body, and let $C$ be a body-fixed reference point.  Write
$r_i=\overrightarrow{CP_i}$ for the position of $P_i$ relative to $C$,
with all position vectors expressed in a common right-handed coordinate
system with standard basis $e_1,e_2,e_3\in\mathbb R^3$.  We consider
the collinear reference geometry
\[
r_i=s_i e_1,\qquad i=1,2,3,
\]
where
$s=(s_1,s_2,s_3)^T=(-1,0,1)^T.$
Thus, $P_2=C$ and the three observation points lie on the $e_1$-axis. To model a structured calibration perturbation, let
\[
s(\alpha)=s+\alpha h,
\qquad
h=(1,-2,1)^T,
\]
and take $\alpha=1/4$ as the nominal calibration parameter. We encode a first-order perturbation about \(\alpha=1/4\) by the dual parameter
\[
\widehat\alpha=\alpha+\varepsilon=\frac14+\varepsilon,
\qquad
\varepsilon^2=0,
\]
so that
\begin{equation}\label{eq:calibrated-geometry}
s(\widehat\alpha)
=
s(\frac{1}{4})+\varepsilon h,
\qquad
\widehat r_i=[s(\widehat \alpha)]_i e_1.
\end{equation}
Equivalently, if $\alpha(\delta):=\frac{1}{4}+\delta$, then
\[
\left.
\frac{d}{d\delta}s(\alpha(\delta))
\right|_{\delta=0}
=h.
\]
Hence, the infinitesimal part of $s(\widehat\alpha)$ represents the first-order variation of the calibrated geometry at $\alpha=\frac{1}{4}$.

Since $\mathbf1^Ts=\mathbf1^Th=0$, where
$\mathbf1=(1,1,1)^T$, we have
$\mathbf1^Ts(\alpha)=0$
for every $\alpha$.  Thus, $C$ remains the centroid of the three observation points throughout the calibration update.  The family $s(\alpha)$ is used here as a calibration model; it does not represent a physical deformation of the rigid body during the motion measurement.

We next formulate the associated rigid-body motion estimation problem. All quantities are expressed in consistent dimensionless units.  Let $\widehat b_i\in\mathbb D_R^3$ denote the observed velocity of $P_i$, and set
\[
\widehat b
=
(\widehat b_1^T,\widehat b_2^T,\widehat b_3^T)^T.
\]
The unknown motion parameters are collected in
\[
\widehat\xi
=
(\widehat v_C^T,\widehat\omega^T)^T,
\]
where $\widehat v_C$ and $\widehat\omega$ are the translational and
angular velocities, respectively. For a rigid body, the velocity
predicted at the $i$-th observation point by the motion parameters
$\widehat\xi$ is
\[
\widehat v_C+\widehat\omega\times\widehat r_i,
\qquad i=1,2,3.
\]
For $r,u\in\mathbb R^3$, let $[r]_\times u=r\times u$, and define
\[
K=[e_1]_\times
=
\begin{bmatrix}
0&0&0\\
0&0&-1\\
0&1&0
\end{bmatrix}.
\]
Since $\widehat r_i=[s(\widehat\alpha)]_i e_1$, we have
$\widehat\omega\times\widehat r_i
=-[s(\widehat\alpha)]_iK\widehat\omega$.
Hence, the predicted velocity at the $i$-th observation point is
\begin{align}\label{refobs}
\widehat v_C-[s(\widehat\alpha)]_iK\widehat\omega=
\begin{bmatrix}
I_3 & -[s(\widehat\alpha)]_iK
\end{bmatrix}
\widehat\xi.
\end{align}
The coefficient matrices associated with the reference and calibrated geometries are
\begin{equation}\label{eq:motion-matrices}
N=
\begin{bmatrix}
I_3&K\\
I_3&0_{3\times3}\\
I_3&-K
\end{bmatrix},
\qquad
\widehat M=
\begin{bmatrix}
I_3&-[s(\widehat\alpha)]_1K\\
I_3&-[s(\widehat\alpha)]_2K\\
I_3&-[s(\widehat\alpha)]_3K
\end{bmatrix}.
\end{equation}
Since the observed velocity data need not be exactly compatible with
the calibrated geometry, the equation
\[
\widehat M\widehat\xi=\widehat b
\]
may be inconsistent. We therefore use the DMPGI to define the motion estimate
\[
\widehat\xi_{\mathrm{rec}}
:=
\widehat M^\dagger\widehat b.
\]
The corresponding fitted velocity is
\[
\widehat b_{\mathrm p}
:=
\widehat M\widehat\xi_{\mathrm{rec}}
=
\widehat M\widehat M^\dagger\widehat b.
\]

\subsection{DMPGI and the range projector under calibration perturbation}
\label{subsec:theorem-updates}

Throughout this subsection, we identify the reference matrix $N$ with
$N+\varepsilon O_{9\times6}\in\mathbb{DC}_z^{9\times6}$, whose
infinitesimal part is zero.
Let $H=K^TK=I_3-e_1e_1^T=
\operatorname{diag}(0,1,1).$
Then $H$ is the orthogonal projector onto $e_1^\perp$, and
\[
He_1=0,\qquad H^2=H,\qquad HK=KH=K.
\]
For the reference matrix $N$ in~\eqref{eq:motion-matrices}, we obtain
$
N^T N=\operatorname{diag}(3,3,3,0,2,2),
$
and
\[
N^\dagger
=(N^T N)^\dagger N^T
=
\begin{bmatrix}
\tfrac{1}{3}I_3 & \tfrac{1}{3}I_3 & \tfrac{1}{3}I_3\\[1mm]
-\tfrac{1}{2}K & 0_{3\times3} & \tfrac{1}{2}K
\end{bmatrix}
=
\begin{bmatrix}
\tfrac{1}{3}\mathbf{1}^T\otimes I_3\\[1mm]
\tfrac{1}{2}s^T\otimes K
\end{bmatrix}.
\]
Hence, $\operatorname{rank}(N)=5$, and therefore
$\dim\ker(N)=1$. Moreover, since $Ke_1=0$,
\[
N
\begin{bmatrix}
0_3\\
e_1
\end{bmatrix}
=
\begin{bmatrix}
I_3 0_3+Ke_1\\
I_3 0_3+0e_1\\
I_3 0_3-Ke_1
\end{bmatrix}
=
\begin{bmatrix}
Ke_1\\
0_3\\
-Ke_1
\end{bmatrix}
=0.
\]
It follows that
\[
\ker(N)
=
\operatorname{span}
\left\{
\begin{bmatrix}
0_3\\
e_1
\end{bmatrix}
\right\}.
\]
If $\xi=(v^T,\omega^T)^T$ is a solution of $N\xi=b$, then
\[
N
\begin{bmatrix}
v\\
\omega+\alpha e_1
\end{bmatrix}
=
N
\begin{bmatrix}
v\\
\omega
\end{bmatrix}
=b,
\qquad \alpha\in\mathbb{R}.
\]
Therefore, the velocity observations determine the translational velocity and the
$e_2$- and $e_3$-components of the angular velocity, but not the rotational
component about the $e_1$-axis. The resulting motion estimate is consequently
nonunique up to an arbitrary component $\alpha e_1$ in the angular velocity.

Thus, the rank deficiency corresponds to an unobservable rotational component
$\omega_1$. The null space identifies the rotational
component $\omega_1$ that cannot be recovered from the given observation geometry
and therefore characterizes the nonuniqueness of the motion estimate.

The range projector is
\begin{equation}\label{eq:range projector}
NN^{\dagger}
=
\frac{\mathbf1\mathbf1^T}{3}\otimes I_3
+
\frac{ss^T}{2}\otimes H,
\end{equation}
and the complimentary range projector is
\begin{equation}\label{eq:reference-projector}
F_N=I_9-NN^{\dagger}
=I_9-
\frac{\mathbf1\mathbf1^T}{3}\otimes I_3
+
\frac{ss^T}{2}\otimes H,
\end{equation}
which projects onto $\mathcal R(N)^\perp$, the subspace of observation velocity components that are incompatible with the reference rigid body model.

To obtain the factorization required by Theorem~\ref{thmab}~(a), write
\[
N=
\begin{bmatrix}
\mathbf1\otimes I_3&-s\otimes K
\end{bmatrix},
\qquad
\widehat M=
\begin{bmatrix}
\mathbf1\otimes I_3&-s(\widehat\alpha)\otimes K
\end{bmatrix},
\]
define
\begin{equation}\label{eq:left-update}
B=\frac12(hs^T)\otimes H.
\end{equation}
Since $s^T\mathbf1=0$, $s^Ts=2$, and $HK=K$, we have
\[
B(\mathbf1\otimes I_3)=0,
\qquad
B(s\otimes K)=h\otimes K.
\]
Consequently,
\[
(I_9+\widehat\alpha B)N
=
\begin{bmatrix}
\mathbf1\otimes I_3&
-s\otimes K-\widehat\alpha(h\otimes K)
\end{bmatrix}
=
\begin{bmatrix}
\mathbf 1\otimes I_3 &
-(s+\widehat\alpha h)\otimes K
\end{bmatrix}=
\widehat M.
\]
Define $\widehat X=I_9+\widehat\alpha B$, it follows that
\[
\widehat M=\widehat XN.
\]
Since $s^Th=0$, we have
\[
B^2=0,
\qquad
\widehat X^{-1}=I_9-\widehat\alpha B.
\]
Moreover,~\eqref{eq:reference-projector} gives
$BF_N=0,$ $F_NB=B,$
and hence
$\widehat XF_N=F_N.$
Therefore, the hypotheses of Theorem~\ref{thmab}~(a) are satisfied, with
\begin{equation}\label{eq:update-corrections}
\widehat R
=
F_N(I_9-\widehat X^{-1})
=
\widehat\alpha B.
\end{equation}

Theorem~\ref{thmab}~(a) gives the DMPGI and the associated range projector of the calibrated system \(\widehat M=\widehat XN\) in terms of those of the reference system \(N\). To derive explicit expressions for $\widehat M^\dagger$ and
$\widehat M\widehat M^\dagger$, set
\[
Q=\frac{ss^T}{2}\otimes H.
\]
Since $Q^2=Q$ and $B^TB=3Q$, we have
\[
(I_9+\widehat R^T\widehat R)^{-1}
=
I_9-
\frac{3\widehat\alpha^2}
     {1+3\widehat\alpha^2}Q.
\]
The denominator is invertible because its standard part is nonzero. Using \eqref{eq:range projector} and
\[
(I_9+\widehat R)(s\otimes H)
=
s(\widehat\alpha)\otimes H,
\]
Theorem~\ref{thmab}~(a) yields
\begin{align}
\widehat M\widehat M^\dagger
&=
(I_9+\widehat R)NN^\dagger
(I_9+\widehat R^T\widehat R)^{-1}
(I_9+\widehat R^T)
\notag\\
&=
\frac{\mathbf1\mathbf1^T}{3}\otimes I_3
+
\frac{s(\widehat\alpha)s(\widehat\alpha)^T}
     {2(1+3\widehat\alpha^2)}
     \otimes H,
\label{eq:updated-projector}
\end{align}
where $s(\widehat\alpha)^Ts(\widehat\alpha)=
2+6\widehat\alpha^2=
2(1+3\widehat\alpha^2).$

For an observation vector $\widehat b$, the motion estimate is
\[
\widehat\xi_{\mathrm{rec}}=\widehat M^\dagger\widehat b,
\]
and the corresponding fitted velocity and residual are
\[\widehat b_{\mathrm p}=
\widehat M\widehat\xi_{\mathrm{rec}}=(\widehat M\widehat M^{\dagger})\widehat b,
\qquad
\widehat\rho=\widehat b-\widehat b_{\mathrm{p}}=(I_9-\widehat M\widehat M^{\dagger})\widehat b.
\]
Then $\widehat b_{\mathrm p}$ is the component of the observed velocity
compatible with the calibrated motion model, whereas $\widehat\rho$
is the corresponding residual.

Theorem~\ref{thmab}~(a) also gives
\begin{equation}\label{Mdagger-application}
\widehat M^\dagger
=
N^\dagger\widehat X^{-1}\widehat M\widehat M^{\dagger}.
\end{equation}
Since $N^\dagger B=0$, it follows that
$N^\dagger\widehat X^{-1}=N^\dagger,$
and hence
\begin{equation}\label{eq:updated-inverse}
\widehat M^\dagger
=
\begin{bmatrix}
\frac13I_3&
\frac13I_3&
\frac13I_3\\[2mm]
\displaystyle
\frac{s(\widehat\alpha)_1K}{2(1+3\widehat\alpha^2)}&
\displaystyle
\frac{s(\widehat\alpha)_2K}{2(1+3\widehat\alpha^2)}&
\displaystyle
\frac{s(\widehat\alpha)_3K}{2(1+3\widehat\alpha^2)}
\end{bmatrix}.
\end{equation}
Thus, the calibration perturbation enters explicitly into both the range projector \(\widehat M\widehat M^\dagger\) and the DMPGI \(\widehat M^\dagger\) of the calibrated system through \(s(\widehat \alpha)\) and \(\widehat\alpha\).

\subsection{Motion estimation and first-order sensitivity}
\label{subsec:numerical-results}

Consider the velocity observations
\begin{equation}\label{eq:velocity-data}
\widehat b_1=b_1=(1,0,4)^T,\qquad
\widehat b_2=b_2=(1,2,3)^T,\qquad
\widehat b_3=b_3=(1,4,2)^T,
\end{equation}
with zero infinitesimal parts.  These observations are chosen to be exactly consistent with the reference geometry, so that the effect of the calibration perturbation can be isolated from any initial inconsistency between the observations and the reference model.

Indeed, under the reference geometry, the first two observations can be matched by \eqref{refobs}
\[
v_C=\widehat b_2=(1,2,3)^T,\qquad K\omega_{\mathrm{ref}}=\widehat b_1-\widehat b_2=(0,-2,1)^T.
\]
Hence,
\[
\omega_{\mathrm{ref}}=(\lambda,1,2)^T,\qquad \lambda\in\mathbb R.
\]
Moreover,
\[
    v_C-K\omega_{\mathrm{ref}}=(1,4,2)^T=\widehat b_3.
\]
Thus, all three observations are consistent with the reference model,
and hence
\[
\widehat b\in\mathcal R(N),
\qquad
NN^\dagger\widehat b=\widehat b.
\]
The reference system therefore has zero residual, and the motion
parameters recovered by $N^\dagger$ are
\[
\xi=N^\dagger\widehat b=(1,2,3,0,1,2)^T.
\]
Note that the zero fourth component of $\xi$ does not imply that the actual angular velocity about this axis is zero; this component cannot be determined from the collinear velocity observations.

For the dual calibrated model,
\[
\widehat\xi_{\mathrm{rec}}
=
\widehat M^\dagger\widehat b
=
\begin{bmatrix}
\widehat v_C\\
\widehat\omega
\end{bmatrix}.
\]
By~\eqref{eq:updated-inverse}, it follows that
\begin{align}
\widehat v_C
=
\frac{\widehat b_1+\widehat b_2+\widehat b_3}{3}
=
(1,2,3)^T,\qquad
\widehat\omega
=
\frac{
K\sum_{i=1}^3s(\widehat\alpha)_i\widehat b_i
}
{2(1+3\widehat\alpha^2)}
=
\left(
0,
\frac{1}{1+3\widehat\alpha^2},
\frac{2}{1+3\widehat\alpha^2}
\right)^T.
\label{eq:estimated-motion}
\end{align}
The fitted velocity for the $i$-th observation is
\begin{equation}\label{eq:residual-formula}
\widehat b_{i,\mathrm p}
=
\widehat v_C-s(\widehat\alpha)_iK\widehat\omega,\qquad i=1,2,3.
\end{equation}

At the nominal calibration value $\alpha=1/4$,
\[
s(\alpha)=s(\frac{1}{4})
=
\left(
-\frac34,-\frac12,\frac54
\right)^T,
\qquad
1+3\alpha^2=\frac{19}{16}.
\]
The standard parts of~\eqref{eq:estimated-motion}, corresponding to the nominal calibration value $\alpha=1/4$, are therefore
\begin{equation}\label{eq:nominal-estimate}
v_C=(1,2,3)^T,
\qquad
\omega=
\left(
0,\frac{16}{19},\frac{32}{19}
\right)^T.
\end{equation}
The corresponding residuals are
\begin{equation}\label{rho}
\rho_i(\alpha)
=b_i-\bigl(v_C-s(\alpha)_iK\omega\bigr),
\qquad i=1,2,3.
\end{equation}
Substituting $\alpha=1/4$ into the above equation, we obtain
\[
\rho_1=\frac{1}{19}(0,-14,7)^T,\qquad
\rho_2=\frac{1}{19}(0,16,-8)^T,\qquad
\rho_3=\frac{1}{19}(0,-2,1)^T.
\]
Thus,
\begin{equation}\label{eq:residual-energy}
\|\rho\|_2^2
=
\frac{30}{19},
\end{equation}
where $\rho=(\rho_1^T,\rho_2^T,\rho_3^T)^T$. Although the fixed
observations are exactly consistent with the reference model,
$\widehat b\in\mathcal R(N)$, they are not exactly consistent with the calibrated geometry at $\alpha=1/4$. Thus, $\rho$ measures the resulting discrepancy, and $\|\rho\|_2^2$ is the squared distance of
the observed velocity vector from the corresponding velocity subspace. The DMPGI therefore yields the least squares motion estimate when the fixed observations are not exactly consistent with the calibrated geometry.

We now examine the first-order sensitivity of the motion estimate with respect to the calibration parameter.  Since
\[
\widehat\alpha=\frac14+\varepsilon,
\]
we have
\[
1+3\widehat\alpha^2
=
\frac{19}{16}+\frac32\varepsilon
\]
and
\[
(1+3\widehat\alpha^2)^{-1}
=
\frac{16}{19}
-
\frac{384}{361}\varepsilon.
\]
Substitution into~\eqref{eq:estimated-motion} gives
\begin{equation}\label{eq:dual-estimate}
\widehat v_C=(1,2,3)^T,
\qquad
\widehat\omega
=
\begin{bmatrix}
0\\[1mm]
\displaystyle
\tfrac{16}{19}-\tfrac{384}{361}\varepsilon\\[2mm]
\displaystyle
\tfrac{32}{19}-\tfrac{768}{361}\varepsilon
\end{bmatrix}.
\end{equation}
Thus, with the observations held fixed, the recovered translational
velocity has no first-order variation, whereas the infinitesimal part
of $\widehat\omega$ gives the first-order variation of the recovered
angular velocity along the calibration path
$\alpha(\delta)=1/4+\delta$ at $\delta=0$. In particular,
\[
\left.
\frac{d}{d\delta}
\omega(\alpha(\delta))
\right|_{\delta=0}
=
\begin{bmatrix}
0\\[2mm]
-\tfrac{384}{361}\\[2mm]
-\tfrac{768}{361}
\end{bmatrix}.
\]
This derivative quantifies the sensitivity of the recovered angular velocity to the calibration parameter.

The residual also depends on the calibration parameter. For real $\alpha$, substitution into \eqref{rho} gives
\[
\|\rho(\alpha)\|_2^2
=
\frac{30\alpha^2}{1+3\alpha^2}.
\]
Along the calibration path $\alpha(\delta)=1/4+\delta$,
the derivative at $\delta=0$ is therefore
\[
\left.
\frac{d}{d\delta}
\|\rho(\alpha(\delta))\|_2^2
\right|_{\delta=0}
=
\frac{3840}{361}.
\]

Finally, the calibration update does not alter the structural unobservability of the collinear configuration. Since $\widehat X$ is
nonsingular and $\widehat M=\widehat XN$,
\[
\ker\widehat M
=
\ker N
=
\left\{
\widehat\lambda
\begin{bmatrix}
0_3\\
e_1
\end{bmatrix}
:
\widehat\lambda\in\mathbb D_R
\right\}.
\]
Thus, rotation about the $e_1$-axis remains unobservable. In particular, the zero first component of $\widehat\omega$ in~\eqref{eq:dual-estimate} does not imply that the angular velocity about this axis is zero; rather, this component cannot be determined from the collinear velocity observations.

This example applies Theorem~\ref{thmab}~(a) to rigid-body motion estimation under a structured calibration perturbation. Using the factorization $\widehat M=\widehat XN$, the calibrated DMPGI $\widehat M^\dagger$ and range projector $\widehat M\widehat M^\dagger$ are obtained from $N$ and $N^\dagger$ to compute the motion estimate and assess consistency. With the observations held fixed, the estimate in dual form simultaneously encodes the nominal estimate and its first-order sensitivity to the calibration parameter. The unchanged null space shows that rotation about the marker axis
remains unobservable.
\section{Equivalent Load Reconstruction for an Elastically Supported Planar Rigid Body}
\label{sec:application}

Load identification estimates applied loads from measured structural
responses. Xu et al.~\cite{Xu2010} combined surface response measurements
with numerical simulations to identify pressure loads and validated
the method under quasi-static loading. Esposito et al.~\cite{Esposito2021}
showed that accurate displacement reconstruction can be obtained even
when limited or noisy measurements yield inaccurate load estimates.
Their subsequent experiments~\cite{Esposito2022} used a pseudoinverse
formulation and examined equivalent loads that reproduce structural
responses without necessarily recovering the actual applied loads.

We consider equivalent load reconstruction for an elastically supported planar rigid body. The support compliance matrix has rank two, so the three load components cannot be uniquely recovered from the measured rotation and displacements. Theorem~\ref{XNYXFFEYE} is used to derive the reconstruction operator
and analyze its sensitivity to the loading position. We first introduce the mechanical model and formulate the reconstruction criterion.

\subsection{Mechanical model and reconstruction criterion}
\label{subsec:planar-model}

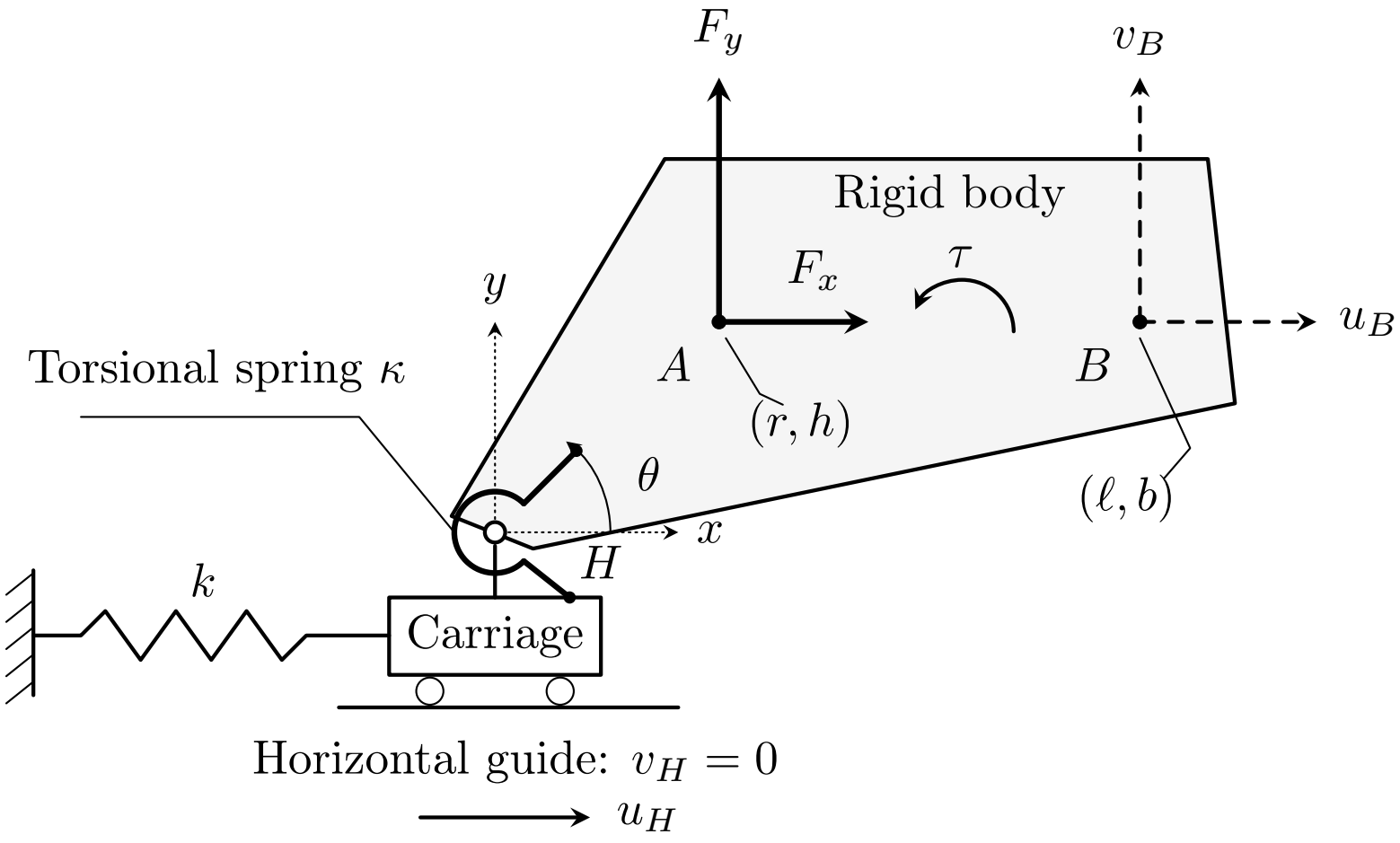
\begin{figure}[htbp]
\centering
\begin{tikzpicture}[
    x=1cm,y=1cm,
    >=stealth,
    font=\small,
    line cap=round,
    line join=round
]

\filldraw[fill=gray!8,thick]
    (-0.32,0.12)
    --(1.25,2.75)
    --(5.25,2.75)
    --(5.45,0.95)
    --(0.28,-0.12)
    --cycle;
\node at (3.35,2.48) {Rigid body};

\draw[->,thin,densely dotted] (0,0)--(1.35,0)
    node[right] {$x$};
\draw[->,thin,densely dotted] (0,0)--(0,1.55)
    node[above] {$y$};

\draw[fill=white,thick]
    (-0.78,-1.05) rectangle (0.78,-0.48);
\node at (0,-0.765) {Carriage};
\draw[thick] (0,-0.48)--(0,-0.10);

\draw[thick] (-1.15,-1.29)--(1.35,-1.29);
\draw[fill=white] (-0.48,-1.17) circle (0.10);
\draw[fill=white] (0.48,-1.17) circle (0.10);
\node[below] at (0.15,-1.40)
    {Horizontal guide: $v_H=0$};

\draw[thick] (-3.40,-0.28)--(-3.40,-1.20);
\foreach \yy in {-1.10,-0.90,-0.70,-0.50,-0.30}{
    \draw (-3.40,\yy)--(-3.60,\yy-0.16);
}

\draw[thick]
    (-3.40,-0.76)--(-3.05,-0.76)
    --(-2.87,-0.58)--(-2.61,-0.94)
    --(-2.35,-0.58)--(-2.09,-0.94)
    --(-1.83,-0.58)--(-1.57,-0.94)
    --(-1.39,-0.76)--(-0.78,-0.76);
\node at (-2.15,-0.35) {$k$};

\draw[->,thick] (-0.55,-2.10)--(0.70,-2.10);
\node[right] at (0.76,-2.10) {$u_H$};

\draw[very thick] (0.2121,0.2121)
    arc[start angle=45,end angle=315,radius=0.30];

\draw[very thick]
    (0.2121,0.2121)--(0.60,0.60);
\fill (0.60,0.60) circle (0.045);

\draw[very thick]
    (0.2121,-0.2121)--(0.55,-0.48);
\fill (0.55,-0.48) circle (0.045);

\draw[fill=white,thick] (0,0) circle (0.075);
\node at (0.78,-0.22) {$H$};

\draw[thin]
    (-0.30,0)--(-1.00,0.85)--(-3.05,0.85);
\node[above] at (-2.05,0.90)
    {Torsional spring $\kappa$};

\fill (1.65,1.55) circle (0.055);
\node[below left] at (1.58,1.49) {$A$};

\node at (2.25,0.80) {$(r,h)$};
\draw[thin]
    (1.70,1.43)--(1.95,1.02)--(2.12,0.94);

\draw[->,very thick] (1.65,1.55)--(2.75,1.55);
\node[above] at (2.35,1.65) {$F_x$};

\draw[->,very thick] (1.65,1.55)--(1.65,3.35);
\node[above] at (1.65,3.38) {$F_y$};

\fill (4.75,1.55) circle (0.055);
\node[below left] at (4.68,1.49) {$B$};

\node at (4.65,0.25) {$(\ell,b)$};
\draw[thin]
    (4.75,1.43)--(5.12,0.62)--(4.93,0.40);

\draw[->,thick,dashed] (4.75,1.55)--(6.05,1.55);
\node[right] at (6.08,1.55) {$u_B$};

\draw[->,thick,dashed] (4.75,1.55)--(4.75,3.35);
\node[above] at (4.75,3.38) {$v_B$};

\draw[->,thick] (3.82,1.48)
    arc[start angle=0,end angle=155,radius=0.38];
\node at (3.43,2.03) {$\tau$};

\draw[->] (0.85,0)
    arc[start angle=0,end angle=52,radius=0.85];
\node[right] at (0.91,0.43) {$\theta$};

\end{tikzpicture}

\caption{Elastically supported planar rigid body in the reference configuration.}
\label{fig:planar-mechanics}
\end{figure}

Consider the planar rigid body in
Figure~\ref{fig:planar-mechanics}, connected at $H$ to a carriage
by a revolute joint with a torsional spring of stiffness
$\kappa>0$. The carriage translates along the horizontal
$x$-axis without rotation and is attached to ground by a
linear spring of stiffness $k>0$. Vertical translation of $H$
is constrained. We assume quasi-static loading and small displacements and rotations about the unloaded equilibrium configuration, taken as the reference configuration.

Let $\theta$ denote the counterclockwise body rotation and
$(u_H,v_H)$ the displacement of $H$. A force $(F_x,F_y)$
acts at a point \(A\) fixed to the body, with reference coordinates
$(r,h)$ relative to $H$, and a couple $\tau$ acts on the body.
Taking counterclockwise moments as positive, the applied
moment about $H$ is
\[
 \tau_H=\tau-hF_x+rF_y,
\] 
where the moment arms $r$ and $h$ are evaluated in the unloaded configuration. We refer to this identity as the load transfer relation. The support relations are
\begin{equation}\label{eq:support-laws}
 \kappa\theta=\tau_H,\qquad
 ku_H=F_x,\qquad
 v_H=0.
\end{equation}
The vertical reaction at $H$ balances $F_y$.

Let $B$ be a measurement point fixed to the body, with reference coordinates $(\ell,b)$ relative to $H$. To first order in $\theta$, the model predicts the following kinematic relations
\begin{equation}\label{eq:measurement-transfer}
 u_B=u_H-b\theta,\qquad
 v_B=v_H+\ell\theta,
\end{equation}
where $u_B$ and $v_B$ denote the horizontal and vertical displacements of $B$, respectively. The corresponding measured values of $\theta$, $u_B$, and $v_B$ are denoted by $\theta_m$, $u_m$, and $v_m$. All geometric offsets $r,h,\ell,b$ are signed and are defined with respect to the reference configuration.

Since $v_H=0$, the model responses satisfy $v_B=\ell\theta$.
The response is determined by the horizontal force $F_x$ and the effective moment combination
$\tau+rF_y$, so the observations cannot uniquely determine
$\tau$ and $F_y$ separately.

Hereafter, all quantities are nondimensionalized, with the original notation retained. The reference scales remain fixed throughout the calibration analysis.
The scaling preserves the form of the support and kinematic relations and is identical for model responses and measurements. All norms are taken in the resulting dimensionless coordinates.

Define the load and observation vectors as
\[
 f=(\tau,F_x,F_y)^T,\qquad
 z=(\theta_m,u_m,v_m)^T.
\]
Let $M\in\mathbb{R}^{3\times3}$ be the load--response matrix
relating the load to the model response vector,
\[
 Mf=(\theta,u_B,v_B)^T.
\]
The reconstruction is defined by
\begin{equation}\label{eq:planar-criterion}
 f_{\mathrm{rec}}:=M^\dagger z,
\end{equation}
the unique minimum-norm solution of the least-squares problem $\min_{f\in\mathbb{R}^3}\|Mf-z\|_2$. The norm $\|f\|_2$ selects a representative under the chosen nondimensionalization and does not represent
elastic energy. The resulting equivalent load need not equal the actual applied load.
The corresponding fitted response and residual are
\[
 z_{\mathrm{fit}}:=Mf_{\mathrm{rec}}=MM^\dagger z:=(\theta_{\mathrm{fit}},u_{\mathrm{fit}},v_{\mathrm{fit}})^T,
 \qquad
 \rho:=z-z_{\mathrm{fit}}.
\]
\subsection{Dual formulation and equivalent load reconstruction}
\label{subsec:planar-dmpgi}

Consider a calibration variation in the horizontal coordinate
of the loading point,
\begin{equation}\label{eq:planar-dual-geometry}
 r(\delta)=r+\delta r_0,\qquad
 \widehat r=r+\varepsilon r_0,\qquad
 \varepsilon^2=0,
\end{equation}
where $\delta\in\mathbb{R}$, $r=r(0)$, and $r_0=r'(0)$, so that
$\widehat r$ has standard part $r$ and infinitesimal coefficient
$r_0$, which is the derivative of $r(\delta)$ at $\delta=0$.
All other model parameters and the observation vector $z$ are held
fixed as $r(\delta)$ varies.

The load transfer, support, and kinematic relations can be written as
\[
 \begin{bmatrix}\tau_H\\F_x\\F_y\end{bmatrix}
 =Y\begin{bmatrix}\tau\\F_x\\F_y\end{bmatrix},
 \qquad
 \begin{bmatrix}\theta\\u_H\\v_H\end{bmatrix}
 =N\begin{bmatrix}\tau_H\\F_x\\F_y\end{bmatrix},
 \qquad
 \begin{bmatrix}\theta\\u_B\\v_B\end{bmatrix}
 =X\begin{bmatrix}\theta\\u_H\\v_H\end{bmatrix}.
\]
Replacing $r$ by $\widehat r$ in $Y$ gives the dual
matrix $\widehat Y$, where

\begin{equation}\label{eq:planar-factors}
 N=
 \begin{bmatrix}
 \kappa^{-1}&0&0\\
 0&k^{-1}&0\\
 0&0&0
 \end{bmatrix},
 \quad
 X=
 \begin{bmatrix}
 1&0&0\\
 -b&1&0\\
 \ell&0&1
 \end{bmatrix},
 \quad
 \widehat Y=
 \begin{bmatrix}
 1&-h&\widehat r\\
 0&1&0\\
 0&0&1
 \end{bmatrix}.
\end{equation}
Thus, $N$ is the support compliance matrix,
$\widehat Y$ transfers the applied load to $H$, and $X$ maps the support displacements to the model response vector $(\theta,u_B,v_B)^T$.
The dual load--response matrix is therefore
\begin{equation}\label{eq:planar-M}
 \widehat M=XN\widehat Y
 =
 \begin{bmatrix}
 \kappa^{-1}&-h\kappa^{-1}&\widehat r\kappa^{-1}\\
 -b\kappa^{-1}&bh\kappa^{-1}+k^{-1}&-b\widehat r\kappa^{-1}\\
 \ell\kappa^{-1}&-\ell h\kappa^{-1}&\ell\widehat r\kappa^{-1}
 \end{bmatrix}.
\end{equation}

Real matrices are regarded as dual matrices with zero
infinitesimal part. In particular, $N$ admits the DMPGI
\[
 N^\dagger=\operatorname{diag}(\kappa,k,0),
\]
with
\[
 E_N:=I_3-N^\dagger N=\operatorname{diag}(0,0,1),
 \qquad
 F_N:=I_3-NN^\dagger=\operatorname{diag}(0,0,1).
\]
These are the orthogonal projectors onto $\ker N$ and
$\ker N^T$, respectively. The matrices $X$ and $\widehat Y$
are nonsingular, with
\[
 X^{-1}=
 \begin{bmatrix}
 1&0&0\\
 b&1&0\\
 -\ell&0&1
 \end{bmatrix},
 \qquad
 \widehat Y^{-1}=
 \begin{bmatrix}
 1&h&-\widehat r\\
 0&1&0\\
 0&0&1
 \end{bmatrix}.
\]
Direct multiplication gives
\begin{equation}\label{eq:planar-hypotheses}
 XF_N=F_N,\qquad E_N\widehat Y=E_N.
\end{equation}
Hence all hypotheses of Theorem~\ref{XNYXFFEYE}
are satisfied.

The matrices in Theorem~\ref{XNYXFFEYE} are
\begin{equation}\label{eq:planar-RL}
 R:=F_N(I_3-X^{-1})
 =
 \begin{bmatrix}
 0&0&0\\
 0&0&0\\
 \ell&0&0
 \end{bmatrix},
 \qquad
 \widehat L:=(I_3-\widehat Y^{-1})E_N
 =
 \begin{bmatrix}
 0&0&\widehat r\\
 0&0&0\\
 0&0&0
 \end{bmatrix}.
\end{equation}
Since all entries are real dual numbers, the conjugate
transpose coincides with the transpose. Set
\[
 \widehat d:=1+\widehat r^2,\qquad
 \phi:=1+\ell^2,\qquad
 c:=\kappa+hkb.
\]
The standard part of $\widehat d$ is $1+r^2>0$,
and $\phi>0$, so both are invertible. Since
\[
 \widehat L\widehat L^T
 =\operatorname{diag}(\widehat r^2,0,0),
 \qquad
 R^TR=\operatorname{diag}(\ell^2,0,0),
\]
the left and right factors in the DMPGI formula given by Theorem~\ref{XNYXFFEYE} are
\begin{align}
 \widehat S_L
 &:=(I_3+\widehat L^T)
    (I_3+\widehat L\widehat L^T)^{-1}
 =
 \begin{bmatrix}
 \widehat d^{-1}&0&0\\
 0&1&0\\
 \widehat r\widehat d^{-1}&0&1
 \end{bmatrix},
 \label{eq:planar-SL}\\
 S_R
 &:=(I_3+R^TR)^{-1}(I_3+R^T)
 =
 \begin{bmatrix}
 \phi^{-1}&0&\ell \phi^{-1}\\
 0&1&0\\
 0&0&1
 \end{bmatrix}.
 \label{eq:planar-SR}
\end{align}
The middle factor is real and independent of $\widehat r$:
\begin{equation}\label{eq:planar-Z}
 Z:=\widehat Y^{-1}N^\dagger X^{-1}
 =
 \begin{bmatrix}
 c&hk&0\\
 kb&k&0\\
 0&0&0
 \end{bmatrix}.
\end{equation}
Theorem~\ref{XNYXFFEYE} therefore yields
\begin{equation}\label{eq:planar-inverse}
 \widehat M^\dagger
 =\widehat S_LZS_R
 =
 \begin{bmatrix}
 c/(\widehat d \phi)&hk/\widehat d&c\ell/(\widehat d \phi)\\
 kb/\phi&k&kb\ell/\phi\\
 \widehat r c/(\widehat d \phi)&
 \widehat r hk/\widehat d&
 \widehat r c\ell/(\widehat d \phi)
 \end{bmatrix}.
\end{equation}

To express the reconstructed load, define
\begin{equation}\label{eq:planar-combinations}
 \gamma:=\frac{\theta_m+\ell v_m}{\phi},\qquad
 p:=k(u_m+b\gamma),\qquad
 q:=\kappa\gamma+hp.
\end{equation}
From equation~\eqref{eq:planar-inverse}, it follows that
\begin{equation}\label{eq:planar-load}
 \widehat f_{\mathrm{rec}}
 =\widehat M^\dagger z
 =
 \begin{bmatrix}
 q/\widehat d\\
 p\\
 \widehat r q/\widehat d
 \end{bmatrix}=:\begin{bmatrix}
     \widehat\tau_{\mathrm{rec}}
     \\\widehat F_{x,\mathrm{rec}}
     \\\widehat F_{y,\mathrm{rec}}
 \end{bmatrix},
 \qquad
 \widehat M\widehat f_{\mathrm{rec}}
 =
 \begin{bmatrix}
 \gamma\\
 u_m\\
 \ell\gamma
 \end{bmatrix}=:\begin{bmatrix}
     \theta_{\mathrm{fit}}\\u_{\mathrm{fit}}
     \\v_{\mathrm{fit}}
 \end{bmatrix}.
\end{equation}
In particular, substituting the fitted rotation $\gamma$ and reconstructed horizontal force $p$ into the moment balance
$ \kappa\theta=\tau-hF_x+rF_y$
gives
\[
 \kappa\gamma
 =\widehat\tau_{\mathrm{rec}}-hp
 +\widehat r\,\widehat F_{y,\mathrm{rec}}.
\]
Hence,
\[
 \widehat\tau_{\mathrm{rec}}
 +\widehat r\,\widehat F_{y,\mathrm{rec}}
 =\kappa\gamma+hp=q.
\]
The corresponding projection matrices are
\begin{equation}\label{eq:planar-projectors}
 \widehat M\widehat M^\dagger
 =
 \begin{bmatrix}
 \phi^{-1}&0&\ell \phi^{-1}\\
 0&1&0\\
 \ell \phi^{-1}&0&\ell^2\phi^{-1}
 \end{bmatrix},
 \qquad
 \widehat M^\dagger\widehat M
 =
 \begin{bmatrix}
 \widehat d^{-1}&0&\widehat r\widehat d^{-1}\\
 0&1&0\\
 \widehat r\widehat d^{-1}&0&
 \widehat r^2\widehat d^{-1}
 \end{bmatrix}.
\end{equation}

To interpret these projectors, consider the real matrices $Y(\delta)$ and $M(\delta)$ obtained by replacing $\widehat r$ with $r(\delta)$.
Since $X$ and $Y(\delta)$ are nonsingular,
$M(\delta)=XNY(\delta)$ has rank two for every real $\delta$. The projector $M(\delta)M(\delta)^\dagger$ maps the observations onto the admissible response space.  Meanwhile, $M(\delta)^\dagger M(\delta)$ removes the component of a load $f$ in $\ker M(\delta)$.
The resulting load $f_{\mathrm{rec}}=M(\delta)^\dagger M(\delta)f$
produces the same response as $f$, since
$M(\delta)f_{\mathrm{rec}}=M(\delta)f.$

With $z$ and all other model parameters fixed, $p$ and $q$
are independent of $\delta$. For the real family $M(\delta)$,
the reconstructed load is
\begin{align}\label{frecdelta1}
 f_{\mathrm{rec}}(\delta)=M(\delta)^\dagger z
 =
 \begin{bmatrix}
 \displaystyle\frac{q}{1+r(\delta)^2}\\[5pt]
 p\\[3pt]
 \displaystyle\frac{r(\delta)q}{1+r(\delta)^2}
 \end{bmatrix}.
\end{align}
Differentiating with respect to $\delta$ at $\delta=0$ gives
\begin{equation}\label{eq:planar-sensitivity}
 f_{\mathrm{rec}}'(0)
 =
 \frac{q r_0}{(1+r^2)^2}
 \begin{bmatrix}
 -2r\\
 0\\
 1-r^2
 \end{bmatrix}.
\end{equation}
Expanding \eqref{eq:planar-load} in $\varepsilon$ gives
\[
\widehat f_{\mathrm{rec}}
=
f_{\mathrm{rec}}(0)
+\varepsilon f_{\mathrm{rec}}'(0),
\]
where $f_{\mathrm{rec}}(0)=f_{\mathrm{rec}}$.
Thus, the coefficient of $\varepsilon$ gives the
first-order sensitivity of the reconstructed load
to the calibration parameter at $\delta=0$.
With the measurements and other model parameters fixed,
varying $r$ leaves the reconstructed horizontal force
and fitted response unchanged, but generally changes
the reconstructed couple and vertical force.

\subsection{Numerical illustration and interpretation}
\label{subsec:planar-numerics}

For numerical illustration, choose the dimensionless parameters
and observation vector
\begin{equation}\label{eq:planar-data}
 \kappa=k=1,\qquad h=b=1,\qquad \ell=2,\qquad
 \widehat r=\frac45+\varepsilon,\qquad z=(\theta_m,u_m,v_m)^T=(1,2,3)^T.
\end{equation}
The prescribed data do not satisfy the model constraint $v=\ell\theta$, allowing us to illustrate how the reconstruction fits observations that are incompatible with the model.

The rotation scale is chosen sufficiently small that $\theta_m=1$ represents a physical rotation within the small-rotation regime.
Taking standard parts in \eqref{eq:planar-M} and
\eqref{eq:planar-inverse} gives
\[
 M=
 \begin{bmatrix}
 1&-1&4/5\\
 -1&2&-4/5\\
 2&-2&8/5
 \end{bmatrix},
 \qquad
 M^\dagger=
 \begin{bmatrix}
 10/41&25/41&20/41\\
 1/5&1&2/5\\
 8/41&20/41&16/41
 \end{bmatrix}.
\]
The quantities in \eqref{eq:planar-combinations} are
\[
 \gamma=\frac75,\qquad
 p=\frac{17}{5},\qquad
 q=\frac{24}{5}.
\]
The reconstructed load at $r=4/5$ and the corresponding fitted response are
\begin{equation}\label{eq:planar-nominal}
 f_{\mathrm{rec}}
 =M^\dagger z=
 \begin{bmatrix}
 120/41\\
 17/5\\
 96/41
 \end{bmatrix},
 \qquad
 z_{\mathrm{fit}}
 =Mf_{\mathrm{rec}}
 =
 \begin{bmatrix}
 7/5\\
 2\\
 14/5
 \end{bmatrix}.
\end{equation}
The residual is
\[
 \rho:=z-z_{\mathrm{fit}}
 =
 \begin{bmatrix}
 -2/5\\
 0\\
 1/5
 \end{bmatrix},
 \qquad
 \|\rho\|_2^2=\frac15.
\]
The residual is nonzero because the prescribed data do not satisfy the model constraint $v=\ell\theta$: $v_m=3$, whereas $\ell\theta_m=2$.

To illustrate the roles of $S_L$ and $S_R$, we compare the full formula with the expressions obtained by omitting either factor.
\begin{table}[htbp]
 \centering
 \caption{Effect of the correction factors on the fitting residual
 and load norm.}
 \label{tab:planar-corrections}
 \vspace{6pt}
 \small
 \renewcommand{\arraystretch}{1.6}
 \begin{tabular}{lccc}
 \hline
 Reconstruction method & Resulting load $f$
 & $\|Mf-z\|_2^2$ & $\|f\|_2^2$\\
 \hline
 $(S_LZS_R)z$
 & $\left(\frac{120}{41},\frac{17}{5},\frac{96}{41}\right)^T$
 & $\frac{1}{5}$
 & $\frac{26249}{1025}$\\
 $(S_LZ)z$
 & $\left(\frac{100}{41},3,\frac{80}{41}\right)^T$
 & $1$
 & $\frac{769}{41}$\\
 $(ZS_R)z$
 & $\left(\frac{24}{5},\frac{17}{5},0\right)^T$
 & $\frac{1}{5}$
 & $\frac{173}{5}$\\
 \hline
 \end{tabular}
\end{table}

Table~\ref{tab:planar-corrections} compares
$f_{\mathrm{rec}}$ with the loads obtained by omitting $S_L$ or $S_R$, where $S_L$ denotes the standard part of $\widehat S_L$. Omitting $S_R$ increases the squared residual from $1/5$ to $1$.
Omitting $S_L$ leaves the squared residual at $1/5$ but increases the squared load norm
from $26249/1025$ to $173/5$. Thus, $S_R$ gives the minimum residual, and $S_L$ gives the smallest load norm for that residual. Without $S_R$, the load norm is smaller, but the residual is larger.

\begin{figure}[htbp]
\centering

\begin{minipage}{0.48\textwidth}
\centering
\begin{tikzpicture}[x=1cm,y=1cm,font=\scriptsize]
\node at (2.1,3.55) {(a) Couple};

\foreach \x/\lab in {0/-0.2,1.05/-0.1,2.1/0,3.15/0.1,4.2/0.2}{
  \draw[gray!20] (\x,0)--(\x,3.1);
  \draw (\x,0)--(\x,-0.07) node[below] {$\lab$};
}
\foreach \val in {2.4,2.7,3.0,3.3,3.6}{
  \pgfmathsetmacro{\yy}{(\val-2.3)*3.1/1.3}
  \draw[gray!20] (0,\yy)--(4.2,\yy);
  \draw (0,\yy)--(-0.07,\yy) node[left] {$\val$};
}
\draw (0,0) rectangle (4.2,3.1);

\node at (2.2,-0.7) {Calibration perturbation $\delta$};
\node[rotate=90] at (-0.9,1.55)
  {Reconstructed couple $\tau_{\mathrm{rec}}$};

\draw[thick,domain=0:4.2,samples=101,variable=\x]
  plot (\x,{(4.8/(1+(0.6+\x/10.5)^2)-2.3)*3.1/1.3});

\draw[thick,dashed,domain=0:4.2,samples=2,variable=\x]
  plot (\x,{(120/41-4800*(\x/10.5-0.2)/1681-2.3)*3.1/1.3});

\draw[thick] (0.45,-1.05)--(1.05,-1.05);
\node[right] at (1.08,-1.05) {Exact};
\draw[thick,dashed] (2.15,-1.05)--(2.75,-1.05);
\node[right] at (2.78,-1.05) {First order};
\end{tikzpicture}
\end{minipage}
\hfill
\begin{minipage}{0.48\textwidth}
\centering
\begin{tikzpicture}[x=1cm,y=1cm,font=\scriptsize]
\node at (2.1,3.55) {(b) Vertical force};

\foreach \x/\lab in {0/-0.2,1.05/-0.1,2.1/0,3.15/0.1,4.2/0.2}{
  \draw[gray!20] (\x,0)--(\x,3.1);
  \draw (\x,0)--(\x,-0.07) node[below] {$\lab$};
}
\foreach \val in {2.1,2.2,2.3,2.4,2.5}{
  \pgfmathsetmacro{\yy}{(\val-2.05)*3.1/0.45}
  \draw[gray!20] (0,\yy)--(4.2,\yy);
  \draw (0,\yy)--(-0.07,\yy) node[left] {$\val$};
}
\draw (0,0) rectangle (4.2,3.1);

\node at (2.2,-0.7) {Calibration perturbation $\delta$};
\node[rotate=90] at (-0.9,1.55)
  {Reconstructed vertical force $F_{y,\mathrm{rec}}$};

\draw[thick,domain=0:4.2,samples=101,variable=\x]
  plot (\x,{(4.8*(0.6+\x/10.5)/(1+(0.6+\x/10.5)^2)-2.05)*3.1/0.45});

\draw[thick,dashed,domain=0:4.2,samples=2,variable=\x]
  plot (\x,{(96/41+1080*(\x/10.5-0.2)/1681-2.05)*3.1/0.45});

\draw[thick] (0.45,-1.05)--(1.05,-1.05);
\node[right] at (1.08,-1.05) {Exact};
\draw[thick,dashed] (2.15,-1.05)--(2.75,-1.05);
\node[right] at (2.78,-1.05) {First order};
\end{tikzpicture}
\end{minipage}

\caption{Exact and first-order load reconstructions along $r(\delta)=4/5+\delta$.}
\label{fig:planar-sensitivity}
\end{figure}
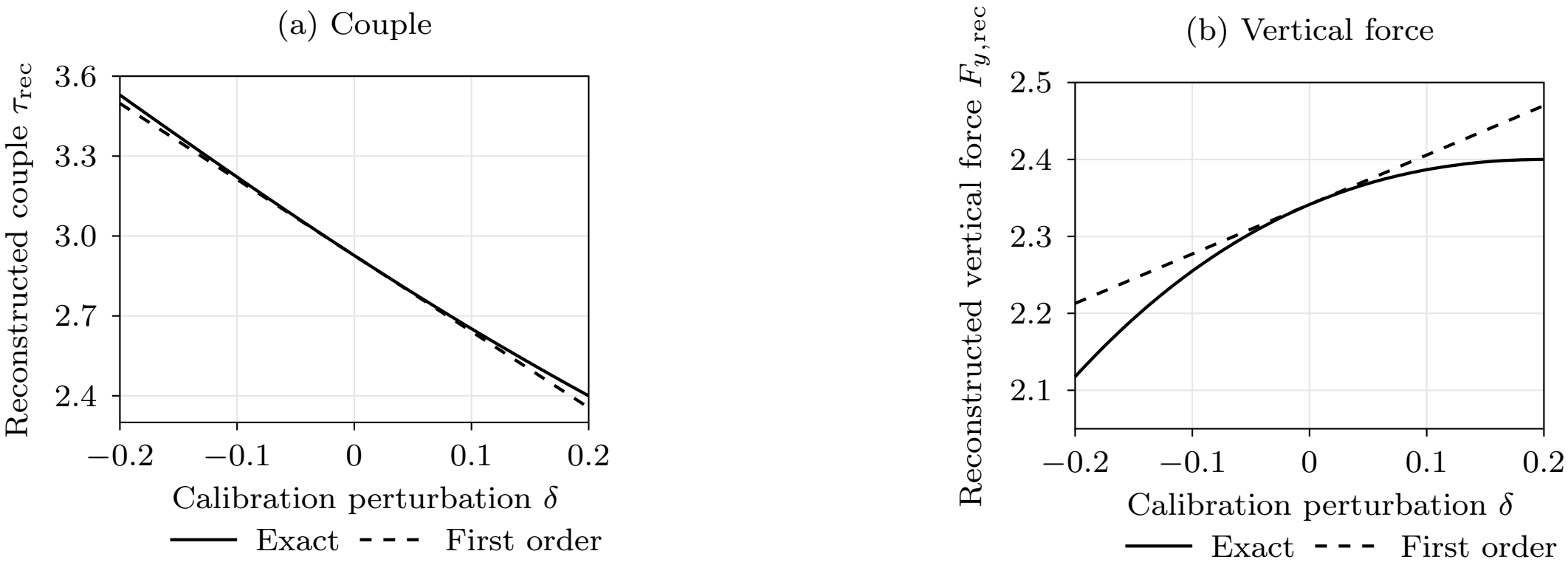

For the dual calculation,
\[
 \widehat d
 =1+\left(\frac45+\varepsilon\right)^2
 =\frac{41}{25}+\frac85\varepsilon,
 \qquad
 \widehat d^{-1}
 =\frac{25}{41}-\frac{1000}{1681}\varepsilon.
\]
Substitution into \eqref{eq:planar-load} yields
\begin{equation}\label{eq:planar-dual-result}
 \widehat f_{\mathrm{rec}}
 =\widehat M^\dagger z=
 \begin{bmatrix}
 120/41\\
 17/5\\
 96/41
 \end{bmatrix}
 +
 \varepsilon
 \begin{bmatrix}
 -4800/1681\\
 0\\
 1080/1681
 \end{bmatrix}.
\end{equation}
The standard part gives the reconstructed load at
$r=4/5$, while the coefficient of $\varepsilon$ gives
its first-order sensitivity along $r(\delta)=4/5+\delta$
at $\delta=0$.
For $\delta\in[-0.2,0.2]$,
Figure~\ref{fig:planar-sensitivity} compares the exact
reconstructed couple and vertical force computed from
\eqref{frecdelta1} with their respective first-order
approximations obtained from \eqref{eq:planar-dual-result}.
Each approximation agrees with the corresponding
exact function in both value and derivative at
$\delta=0$, with an error of $O(\delta^2)$
as $\delta\to0$. Throughout this variation, by \eqref{frecdelta1}, we have
\[
f_{\mathrm{rec}}(\delta)
=
\begin{bmatrix}
\tau_{\mathrm{rec}}(\delta)\\
F_{x,\mathrm{rec}}(\delta)\\
F_{y,\mathrm{rec}}(\delta)
\end{bmatrix}
=
\begin{bmatrix}
\displaystyle \frac{24}{5(1+(r(\delta))^2)}\\[2.5mm]
\displaystyle {17}/{5}\\[2mm]
\displaystyle \frac{24r(\delta)}{5(1+(r(\delta))^2)}
\end{bmatrix}.
\]
Then
\[
 F_{x,\mathrm{rec}}(\delta)=\frac{17}{5},\qquad
\tau_{\mathrm{rec}}(\delta)+r(\delta)F_{y,\mathrm{rec}}(\delta)
=
\frac{24}{5(1+(r(\delta))^2)}
+
\frac{24(r(\delta))^2}{5(1+(r(\delta))^2)}
=
\frac{24}{5}.
\]
From \eqref{eq:planar-M}, we obtain
\[
M(\delta)
=
\begin{bmatrix}
1 & -1 & r(\delta)\\
-1 & 2 & -r(\delta)\\
2 & -2 & 2r(\delta)
\end{bmatrix}.
\]
Then
 \[
M(\delta)f_{\mathrm{rec}}(\delta)
=
\begin{bmatrix}
\tau_{\mathrm{rec}}(\delta)-F_{x,\mathrm{rec}}(\delta)+r(\delta)F_{y,\mathrm{rec}}(\delta)\\
-\tau_{\mathrm{rec}}(\delta)+2F_{x,\mathrm{rec}}(\delta)-r(\delta)F_{y,\mathrm{rec}}(\delta)\\
2(\tau_{\mathrm{rec}}(\delta)-F_{x,\mathrm{rec}}(\delta)+r(\delta)F_{y,\mathrm{rec}}(\delta))
\end{bmatrix}
=
\begin{bmatrix}
7/5\\
2\\
14/5
\end{bmatrix},
\]
and
\[
 \tau_{H,\mathrm{rec}}(\delta)=\tau_{\mathrm{rec}}(\delta)-F_{x,\mathrm{rec}}(\delta)+r(\delta)F_{y,\mathrm{rec}}(\delta)=\frac75.
\]
Thus, varying the loading coordinate changes the reconstructed couple and vertical force, while leaving the horizontal force, fitted response, and reconstructed moment about $H$ unchanged.

The first-order approximations obtained from
\eqref{eq:planar-dual-result} are
\[
\tau_{\mathrm{rec}}^{(1)}(\delta)
=
\frac{120}{41}-\frac{4800}{1681}\delta,
\qquad
F_{y,\mathrm{rec}}^{(1)}(\delta)
=
\frac{96}{41}+\frac{1080}{1681}\delta.
\]
These affine functions are plotted as dashed lines
in Figure~\ref{fig:planar-sensitivity}.
They are tangent to the corresponding exact curves
at $\delta=0$, with intercepts and slopes given by
the standard part and the coefficient of $\varepsilon$
in \eqref{eq:planar-dual-result}, respectively.
The approximation errors are $O(\delta^2)$
as $\delta\to0$.

For each $\delta$, it is easy to obtain that
\[
 \ker M(\delta)
 =
 \operatorname{span}
 \left\{
 \begin{bmatrix}
 -r(\delta)\\
 0\\
 1
 \end{bmatrix}
 \right\}.
\]
Adding a multiple of this vector to
$f_{\mathrm{rec}}(\delta)$ leaves the fitted response unchanged. The example therefore illustrates both the construction
of an equivalent load by Theorem~\ref{XNYXFFEYE} and the sensitivity of that selected load to geometric calibration.

\section*{Funding}
\begin{itemize}
\item Daochang Zhang is supported by the National Natural Science Foundation of China (NSFC) (No. 11901079), China Postdoctoral Science Foundation (No. 2021M700751), and the Scientific and Technological Research Program Foundation of Jilin Province (No. JJKH20190690KJ; No. JJKH20220091KJ; No. JJKH20250851KJ).
\end{itemize}

\section*{Conflict of Interest}
The authors declare that they have no potential conflict of interest.

\section*{Data Availability}
Data sharing not applicable to this article as no datasets were generated or analyzed during the current study.


\bibliographystyle{abbrv}

\end{document}